\documentclass[lettersize,journal]{IEEEtran}
\usepackage{amsmath,amsfonts}
\usepackage{amssymb}
\usepackage{amsthm}

\newcommand{\vect}[1]{\boldsymbol{#1}} 
\newcommand{\mat}[1]{\mathbf{#1}}

\everymath{\displaystyle}              

\usepackage{algorithmic}
\usepackage{algorithm}

\usepackage{array}

\usepackage{multirow}
\usepackage{makecell}
\usepackage{booktabs}
\usepackage{tabularx}

\usepackage[figuresright]{rotating}

\ifCLASSOPTIONcompsoc\usepackage[caption=false,font=normalsize,labelfont=sf,textfont=sf]{subfig}
\else
  \usepackage[caption=false,font=footnotesize]{subfig}
\fi
\usepackage{textcomp}
\usepackage{stfloats}
\usepackage{url}
\usepackage{verbatim}

\usepackage{graphicx}

\usepackage{cite}

\usepackage[
  colorlinks,
  linkcolor=red,
  anchorcolor=blue,
  citecolor=green 
]{hyperref}

\makeatletter
\newcommand{\ALC@uniqueautorefname}{Line}
\makeatother

\def\equationautorefname~#1\null{Eq.~(#1)\null}

\usepackage[table]{xcolor}

\usepackage{xcolor}

\definecolor{myblue}{RGB}{0,0,0} 
\definecolor{leadcol}{RGB}{238,244,250}  
\definecolor{bandbg}{RGB}{242,244,247}

\begin{document}

\title{Agentic Control of Post-Drift Evolutionary Adaptation for Streaming Data-Driven Optimization}

\author{Yuan-Ting Zhong, Yue-Jiao Gong,~\IEEEmembership{Senior Member,~IEEE}, Ze-Yuan Ma, Ting Huang, and Jun Zhang,~\IEEEmembership{Fellow,~IEEE} 

\thanks{Corresponding Author: Yue-Jiao Gong.}
}

\maketitle

\begin{abstract}
Streaming data-driven evolutionary algorithms (SDDEAs) have emerged as a promising paradigm for dynamic optimization problems relying solely on streaming data, where objective landscapes change under concept drift. 
Although recent drift-aware SDDEAs can detect drift from streams, their post-drift adaptation still relies on handcrafted knowledge-reuse heuristics and static search configurations, ignoring the tight coupling between historical transfer and evolutionary search and limiting cross-task adaptability across diverse drifts. 
To address these limitations, we propose CHASE, a closed-loop holistic agentic system that formulates post-drift adaptation as an environment-level Markov decision process and coordinates historical knowledge reuse with evolutionary search control via reinforcement learning. 
Upon identifying a new environment, CHASE employs a cross-environment multi-actor policy network to model pairwise interactions between the current and past environments. Specifically, a historical knowledge actor evaluates their relevance to assign adaptive reuse weights while aggregating a historical context; combined with the current environment state, this context conditions the evolutionary search actors to configure operators and control parameters. 
Driven solely by objective scale- and variable dimension-invariant feedback, the frozen policy generalizes directly to unseen problems without fine-tuning. 
Comprehensive experiments evaluated our method across unseen out-of-distribution benchmarks and real-world dynamic wind farm wake steering optimization, demonstrating that CHASE significantly outperforms state-of-the-art SDDEAs in optimization performance, tracking accuracy, and generalization.
\end{abstract}

\begin{IEEEkeywords}
Dynamic optimization, 
learning to optimize, 
meta-black-box optimization, 
streaming data-driven optimization.
\end{IEEEkeywords}

\section{Introduction}
\IEEEPARstart{M}{any} real-world optimization problems arise in dynamic environments and are driven by continuously arriving data~\cite{becker2025closed,wu2025traffic,wang2023data,li2021adaptive}.
For instance, in wind farm control, monitoring systems continuously collect data such as wind speed, direction and air density~\cite{meyers2022Wind,howland2019wind}.
Moreover, wind conditions may change unpredictably due to factors like weather or atmospheric fluctuations~\cite{nilsen2026hierarchical}, causing concept drift, where data distribution evolves over time~\cite{gama2004learning}.
In such scenarios, explicit fitness evaluations are unavailable for evolutionary algorithms (EAs) to use, as the objective function is unknown.
Meanwhile, concept drift causes the optima to change over time, giving rise to streaming data-driven optimization (SDDO) problems, which require optimization methods to rapidly track the moving optima under varying drift patterns.

To address these issues, Streaming Data-Driven Evolutionary Algorithms (SDDEAs) have been developed by constructing surrogate models from streaming data and reusing knowledge acquired from previous environments~\cite{zhong2024sddobench,yang2023data,zhang2024solving,liu2025data}.
Existing methods mainly exploit historical knowledge at the solution and surrogate levels: high-quality solutions from previous environments can be reused to warm-start the current population, while historical surrogate models can be transferred or ensembled to improve landscape approximation under limited newly arrived data~\cite{li2023data,liu2025data,luo2018surrogate,wu2024surrogateassisted,zhao2023surrogateassisted,zhang2024solving}.
Despite having achieved some success, these approaches generally assume that environment changes are known a priori by treating each data batch as a separate environment, failing to handle concept drifts in continuous streams.
More recently, drift-aware approaches have been introduced to account for different patterns of concept drift by continuously detecting environmental changes, improving both optimization effectiveness and computational efficiency~\cite{zhong2025data,wu2026gem}.
Going a step further, TRACE learns a transferable drift detector that can be plugged into many SDDEAs and generalizes drift detection across diverse problems~\cite{zhong2026trace}.

Although recent drift-aware SDDEAs are capable of detecting environmental changes under varying drifts, the following post-drift adaptation issues remain unsolved:
\begin{enumerate}
    \item Existing SDDEAs still rely heavily on handcrafted heuristics for historical knowledge reuse, alongside predetermined operators and static parameters for evolutionary search.
    However, the utility of historical knowledge varies substantially across different drifts, whereas the search requirements depend on the characteristics of each environment.
    Consequently, such static mechanisms may lead to knowledge mismatch and misalignment between search configurations and the current problem landscape.
    \item Furthermore, existing SDDEAs typically treat historical knowledge reuse and evolutionary search as decoupled modules, ignoring their tight interdependence.
    Incorporating historical surrogate models alters the approximated landscape guiding the search, while reusing promising historical solutions reshapes the initial population distribution, thereby affecting the suitability of operators and parameter configurations. 
    In turn, the search outcomes govern the quality of surrogate models and solutions available for reuse in subsequent environments.
\end{enumerate}

\begin{figure}[t]
    \centering
    \includegraphics[width=\linewidth]{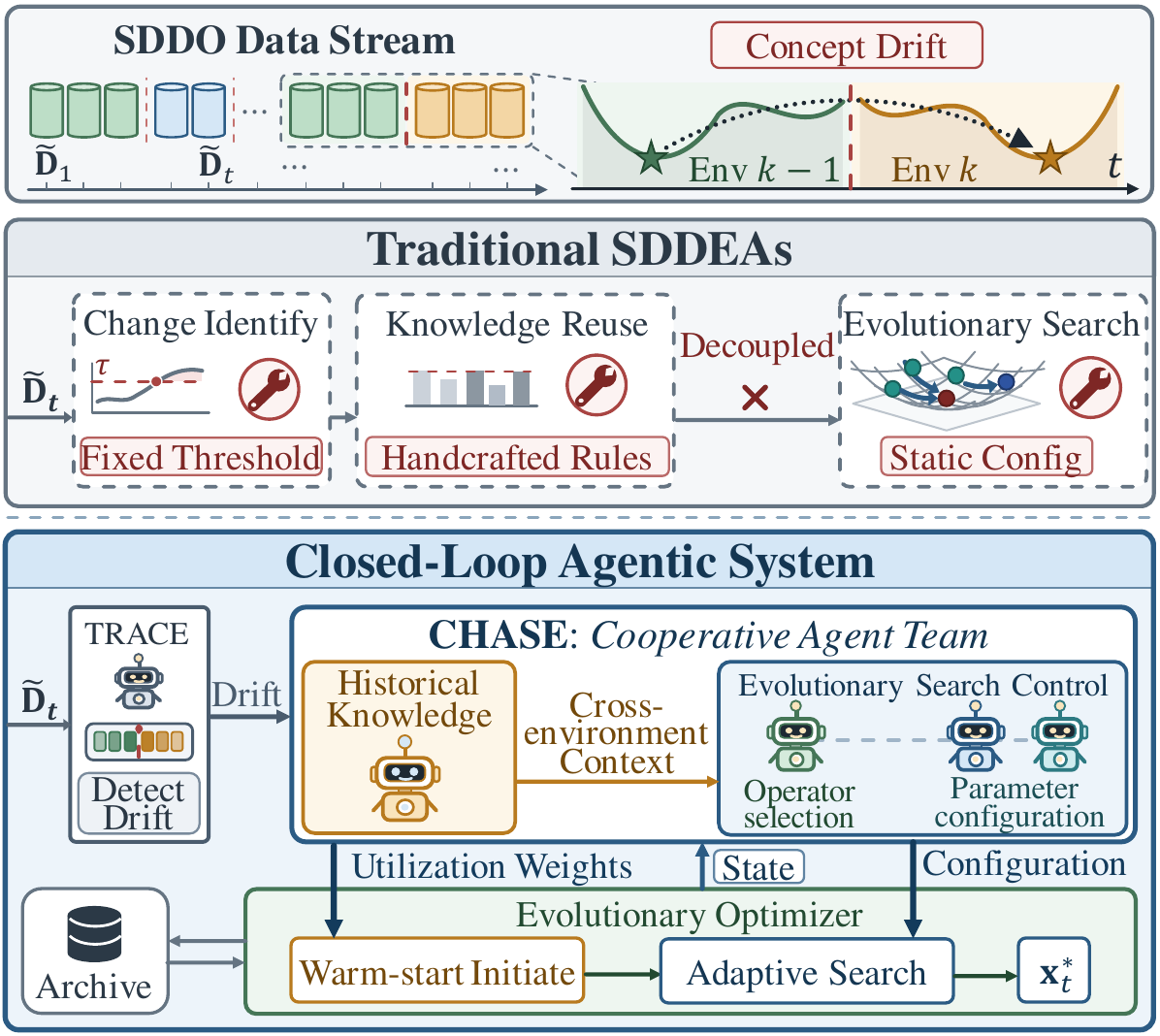}
    \caption{Comparison between existing SDDEAs and our proposed closed-loop agentic system under SDDO.}
    \label{fig:overview}
\end{figure}

To tackle these intricate cross-environment adaptation challenges, we propose a \textbf{C}losed-loop \textbf{H}olistic \textbf{A}gentic \textbf{S}ystem for \textbf{E}volution, called \textbf{CHASE}. 
Operating in a bi-level closed loop, CHASE pairs a team of cooperative agents that jointly make the adaptation decisions with an underlying evolutionary optimizer that executes them. 
Specifically, CHASE is the control counterpart of the drift detector TRACE~\cite{zhong2026trace}: TRACE detects when the environment changes, and CHASE adapts once a change is detected. 
Together, the two methods automate the SDDEA pipeline, with detection and adaptation both driven by learned policies instead of handcrafted rules, as contrasted in \autoref{fig:overview}. 
The main contributions of this paper are as follows:
\begin{itemize}
    \item \textbf{Closed-Loop Control Paradigm:} We establish a holistic closed-loop control paradigm for SDDO by integrating drift detection with post-drift adaptation. 
    Specifically, CHASE models post-drift response as an environment-level Markov decision process to automate the adaptation pipeline.
    For each new environment, the controller perceives the current environment and historical states to jointly regulate historical knowledge transfer and configure evolutionary search, guiding the evolutionary optimizer toward rapid recovery and long-term knowledge accumulation across diverse drifts. 
    \item \textbf{Synergistic Multi-Agent Architecture:} We design a cooperative multi-actor architecture to explicitly coordinate historical knowledge reuse and evolutionary search configuration. 
    Instead of decoupling them, we design a hierarchical mechanism where a historical knowledge actor evaluates environmental interactions to form an aggregated context. This context dynamically conditions specialized search actors for operator selection and parameter control, establishing a bidirectional synergy that aligns the search trajectory with the evolving landscape.

    \item \textbf{Invariant State-Based Transferable Control:} We devise scale- and dimension-invariant state representations from streaming data with permutation-equivariant archive encoding and train the controller using scale-invariant feedback. 
    As a result, the control policy can be directly reused on unseen out-of-distribution cases under diverse drifts, including zero-shot application on real-world dynamic wind farm wake steering problems.
    
\end{itemize}

We compare our proposed algorithm with state-of-the-art methods on a series of out-of-distribution SDDO benchmarks and practical problems. The experimental results verify the effectiveness and superiority of our CHASE.

The remainder of this paper is organized as follows. \autoref{sec:related-work} introduces the problem formulation and related work. \autoref{sec:proposal} details the proposed CHASE. \autoref{sec:experiment} presents the experimental results and analyses, and~\autoref{sec:wind_farm} demonstrates the application to dynamic wind farm wake steering optimization. Finally, \autoref{sec:conclusion} concludes the paper.

\section{Background and Related Work}
\label{sec:related-work}

\subsection{SDDO and SDDEAs}
The Streaming Data-Driven Optimization (SDDO) problem is characterized by an unknown, time-varying objective function and continuously arriving data, where concept drift causes the problem landscape and global optima to evolve over time without predefined environment boundaries. 
Across time points $t\in \{1,\cdots,T\}$, only a very limited number of data points are observed at each step, while the explicit form of the objective function $f_t$ remains unavailable.
Based exclusively on such passively observed data, the goal is to continuously track the dynamically changing optimum $ \vect{x}_t^{\star} = \arg\min_{\vect{x}} f_t(\vect{x})$ throughout the stream.

SDDEAs construct surrogate models solely from streaming data to guide evolutionary search, updating surrogates and transferring historical knowledge upon environmental changes to accelerate adaptation.
Existing studies mainly exploit historical knowledge at the solution and surrogate levels. 
\textit{At the solution level}, 
SAEF-1GP~\cite{luo2018surrogate} injects the best-found solution from the most recent environment into the current dataset. 
SAEA/MPCP~\cite{zhao2023surrogateassisted} uses clustering and multidirectional differential prediction over promising solutions from adjacent environments to initialize the current population. 
SAEA-TL~\cite{wu2024surrogateassisted} selects historical data according to the prediction errors of their associated surrogates.
DETO~\cite{li2023data} clusters historical model parameters to identify corresponding past promising solutions.
\textit{At the surrogate model level}, 
DSE-MFS~\cite{yang2023data} maintains a surrogate model pool and combines historical models through weighted integration. 
Zhang et al.~\cite{zhang2024solving} employ meta-learning to initialize surrogate models for new environments using knowledge accumulated from previous models.
FDDEDO~\cite{wen2026fddedo} performs gradient-based surrogate meta-training across historical environments for surrogate aggregation. 
Several studies further \textit{integrate both levels}.
For instance, 
ST-MOEA~\cite{liu2025data} transfers historical surrogate hyperparameters to current models and selects reliable solutions from populations generated using two types of surrogates. 
DDMFEA~\cite{liu2025ddmfea} exploits historical knowledge via surrogates for objective prediction while sharing promising solutions across complementary formulations within a multi-form evolutionary framework.
While offering promising directions for SDDO problems, these SDDEAs assume known drift intervals or access to full data of each environment before optimization. 
This leads them to treat each data batch as a distinct environment, which fails to capture the unpredictable nature of real-world data streams.
To support continuous streams with unpredictable drifts, DASE~\cite{zhong2025data} combines statistical drift detection with a bi-level warm-start optimization mechanism. TRACE~\cite{zhong2026trace} takes a step forward by learning a transferable drift detector generalizing environmental change across different tasks. 

Collectively, these studies demonstrate the promise of drift-aware knowledge reuse in streaming environments.
However, several limitations remain in existing SDDEAs regarding post-drift adaptation. 
First, even with effective drift detection, existing methods still rely on handcrafted heuristics for historical knowledge selection, often causing knowledge mismatch across varying drifts. 
Moreover, evolutionary search for each new environment typically employs predetermined operators and static parameters, which frequently misalign with the evolving problem landscape across environments and tasks. 
In addition, most frameworks design knowledge reuse independently of search control, neglecting their tight bidirectional ties. 
These challenges underscore the pressing need for learning-based algorithms capable of coordinated and generalizable post-drift adaptation under data streams.

\subsection{Meta-Black-Box-Optimization}
To tackle the intricate cross-environment adaptation challenges in SDDO, it is imperative to transition from rigid, manually designed rules to an automated, learning-based mechanism capable of dynamically adjusting search behaviors in response to evolving landscapes. 
In this context, meta-black-box optimization (MetaBBO)~\cite{ma2025toward,ma2023metabox,ma2026metabox2} naturally provides a solution. 
In the paradigm, a meta-level policy, trained via reinforcement learning (RL), regulates a low-level optimizer through sequential decision-making across a distribution of optimization tasks.

The majority of existing MetaBBO methods focus on \emph{static optimization environments}, learning adaptive operator configuration, parameter control, or algorithm selection~\cite{sharma2019deep,sun2021learning,tian2023deep,li2014adaptive,guo2024deep}.
Recent advances investigate coordinated multi-component configuration by adjusting multiple modules simultaneously~\cite{xue2022multiagent,yi2023automated}. 
In addition to expanding the control scope, other works focus on cross-task generalization across unseen problem landscapes by introducing attention-based policies~\cite{lange2023lga,ma2024auto} or learnable neural landscape representations~\cite{ma2025neural}. 
However, these methods generally assume static problem landscapes or readily accessible ground-truth fitness evaluations, rendering them ineffective for real-world computationally expensive problems or dynamic environments.
 
To address limited evaluation budgets, several recent studies have begun extending MetaBBO to \emph{data-driven optimization}. 
For instance, B2Opt~\cite{li2025b2opt} learns a generalizable neural optimizer that reduces the heavy reliance on fitness evaluation, while Cai \emph{et al.}~\cite{cai2025learning} employ deep RL to adaptively manage surrogate models. 
In parallel, some studies have begun exploring MetaBBO in \emph{dynamic environments}, such as integrating Q-learning with evolutionary search for long-term cross-environment dependencies~\cite{zhang2023surrogate}, transferring learned change-response patterns~\cite{xie2025evolutionary,hu2025dynamic}, or pretraining policies to guide rapid  adaptation~\cite{ma2026from}.

Despite these advances, existing MetaBBO methods remain fundamentally constrained when extended to the post-drift adaptation in SDDO. This is because their underlying assumptions, namely, access to static batched datasets or full evaluative feedback, break down in streaming environments. 
First, most existing MetaBBO approaches construct states from ground-truth fitness evaluations, which are unavailable for SDDO problems. 
Moreover, prior controllers typically treat each post-drift optimization as an isolated run, failing to transfer search experience across sequential drifts. 
Consequently, little attention has been paid to rapid post-drift adaptation in streaming data-driven environments, where a controller must rapidly respond to unpredictable environmental shifts solely from limited newly arrived data.
To bridge these gaps, CHASE extends MetaBBO to a closed-loop control paradigm over the entire SDDEA pipeline, integrating a cooperative multi-actor policy with scale-invariant state representations to enable rapid, coordinated, and reusable post-drift adaptation in streaming data-driven optimization.

\subsection{Plug-and-Play Drift Detector: TRACE}
\label{sec:TRACE}
As discussed above, rapid post-drift adaptation requires first knowing when the environment has changed. To address this prerequisite, we directly adopt TRACE~\cite{zhong2026trace}, a learning-based, plug-and-play concept drift detector tailored for SDDO, as the detection module in our framework. 
TRACE first employs a principled stream tokenization module to convert continuously arriving data streams and their surrogate-related statistics into a structured sequence of tokens. 
Then, a dual-attention sequence encoder combining global and local multi-head self-attention captures both long-range temporal dependencies and localized distributional shifts across diverse drift types and time scales. 
Finally, a drift classification head processes the encoded temporal representations to predict whether a concept drift has occurred.
Trained offline across diverse drifts, TRACE can be plugged directly into streaming optimizers to detect environmental changes on unseen SDDO tasks.

\section{Proposed Algorithm}
\label{sec:proposal}
\subsection{Overview}

\begin{figure*}
    \centering
    \includegraphics[width=0.95\linewidth]{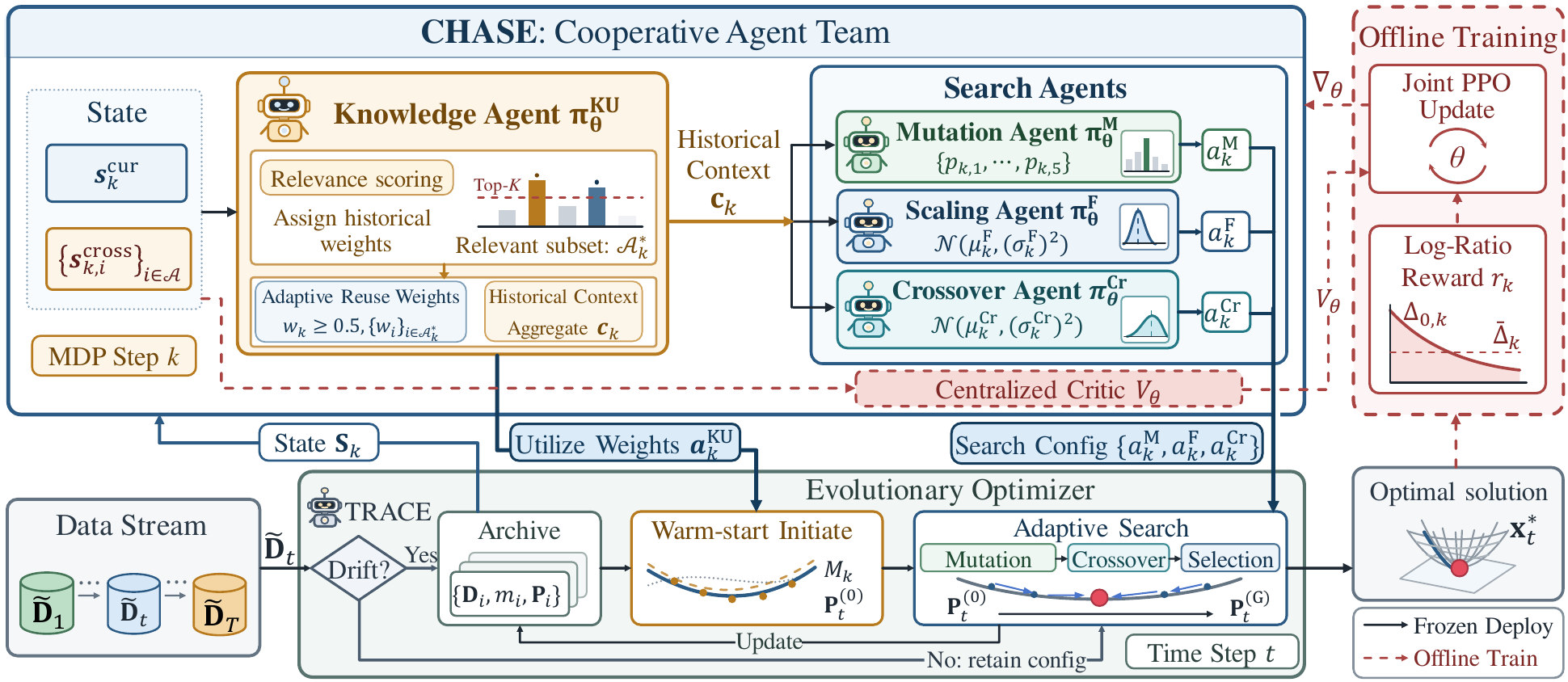}
    \caption{The overview framework of CHASE.}
    \label{fig:framework}
\end{figure*}

\begin{algorithm}[t]
\caption{CHASE}
\label{alg:lead}
\small
\begin{algorithmic}[1]
\REQUIRE~\\
$\{\tilde{\mat{D}}_t\}_{t=1}^T$: Data stream; $\pi_{\theta}$: Trained controller; $L_{\max}$: Maximum archive capacity; $G$: Maximum evolution generation; $G_{\text{q}}$: evolution generation for probe population; $n_{\text{p}}$: population size; $n_{\text{q}}$: probe population size.
\ENSURE~ The optimal solution for time $t$
\STATE Initialize $k \leftarrow 1$ and archive $\mathcal{A}$ with the first environment, storing data $\mat{D}_1$, surrogate $m_1$, and population $\mat{P}_1^{(G)}$
\FOR{$t = 2$ to $T$}
    \STATE Detect drift via TRACE using $\tilde{\mat{D}}_t$
    \IF{Drift is detected}
        \STATE $k \leftarrow k + 1$, $\mat{D}_k \leftarrow \tilde{\mat{D}}_t$, and build current surrogate $m_k$
        \STATE Sample $\mat{Q}_{k}^{(0)}$ via LHS and evolve to $\mat{Q}_k^{(G_{\text{q}})}$ via fixed DE
        \STATE Construct current state $\mat{S}_k = (\vect{s}_k^{\text{cur}}, \{\vect{s}_{k,i}^{\text{cross}}\}_{i \in \mathcal{A}})$
        \STATE Obtain action $\mat{A}_k = \{\vect{a}_k^{\text{KU}}, a_k^{\text{M}}, a_k^{\text{F}}, a_k^{\text{Cr}}\}$ via $\pi_{\theta}(\mat{S}_k)$
        \STATE Transfer historical knowledge based on $\vect{a}_k^{\text{KU}}$ to form the warm-started population $\mat{P}_t$ and enhanced surrogate $M_k$
        \STATE $G_t \leftarrow G - \lceil (G_{\text{q}} n_{\text{q}}) / n_{\text{p}} \rceil$
    \ELSE
        \STATE Update $\mat{D}_k \leftarrow \mat{D}_k \cup \tilde{\mat{D}}_t$ and surrogate $m_k$, sample $\mat{P}_t$ using LHS
        \STATE $G_t \gets G$
    \ENDIF
    \STATE Evolve $\mat{P}_t$ on $M_k$ via DE configured by $\{a_k^{\text{M}}, a_k^{\text{F}}, a_k^{\text{Cr}}\}$ to obtain $\mat{P}_t^{(G_t)}$ and optimal solution $\vect{x}_t^*$
    \STATE Update archive $\mathcal{A}$ with $\{\mat{D}_k, m_k, \mat{P}_t^{(G_t)}\}$ under $L_{\max}$
    \RETURN $\vect{x}_t^*$
\ENDFOR
\end{algorithmic}
\end{algorithm}

As illustrated in \autoref{fig:framework}, CHASE operates across fine-grained data arrival time steps $t$, formulating post-drift adaptation as an environment-level Markov decision process (MDP) indexed by $k$ (\autoref{sec:mdp}).
At each time step $t$, CHASE relies on the pretrained drift detector TRACE~\cite{zhong2026trace} to detect the newly arrived data $\tilde{\mathbf{D}}_t$, while the underlying evolutionary optimizer constructs a surrogate model and a historical archive $\mathcal{A}$ to support differential evolution (DE) search. 
For each new environment, CHASE constructs a structured state from the current optimization condition and archived environments, upon which the cooperative multi-actor controller generates coupled adaptation decisions (\autoref{sec:policy}).
In particular, the controller evaluates cross-environment interactions between the current and past environments to assign adaptive reuse weights for surrogate enhancement and elite population initialization, while jointly conditioning DE operator and parameter configurations on both the current state and the aggregated historical context. 
When no drift is detected, the evolutionary optimizer retains the assigned search configuration for search consistency, closing the feedback loop for future adaptation. 
As detailed in~\autoref{sec:training}, the controller is trained offline via reinforcement learning and frozen for deterministic zero-shot deployment on unseen streaming tasks. 
The pseudocode of CHASE is outlined in~\autoref{alg:lead}.

\subsection{Post-Drift Adaptation as Environment-Level Sequential Decisions}
\label{sec:mdp}
Successive environments exhibit structural correlations, so it is inefficient to optimize a new environment from scratch~\cite{yazdani2021surveya}. 
Moreover, a fixed evolutionary search configuration is not consistently effective across diverse fitness landscapes~\cite{ma2024auto,guo2024deep,ma2025toward}.
Consequently, post-drift adaptation is inherently a sequential decision-making process: the historical knowledge utilization and evolutionary search in the current environment not only govern immediate optimization performance but also influence future adaptation through the archived knowledge in subsequent environments.
Accordingly, CHASE formulates this post-drift adaptation as an environment-level MDP, transforming handcrafted drift responses into a long-term return optimization problem solvable via reinforcement learning.

\subsubsection{State}
In SDDO, only very limited data are observed for a newly emerged environment, and diverse types of concept drift render the utility of historical knowledge from past environments highly uncertain.
Therefore, to support effective post-drift control policy learning, we designed a structured state that profiles both the current environment condition and cross-environment historical relationships.
Specifically, when a new environment $k$ is detected, the state is defined as $\mat{S}_k = (\vect{s}_k^{\text{cur}}, \{\vect{s}_{k,i}^{\text{cross}}\}_{i \in \mathcal{A}})$.
From the current environment perspective, $\vect{s}_k^{\text{cur}}$ consists of three complementary categories derived from the newly arrived data and a lightweight probing search on the new surrogate: (i) \textit{probed population distribution}, e.g., the spatial and predicted-fitness dispersion of the probing population, aiding in assessing the distribution and diversity of current individuals; (ii) \textit{surrogate reliability}, e.g., the relative prediction error of the current surrogate, indicating how heavily adaptation should rely on historical models; and (iii) \textit{probing search behavior}, e.g., offspring success rate, informing subsequent evolutionary search control.
From the cross-environment perspective, each $\vect{s}_{k,i}^{\text{cross}}$ characterizes the transferability of an archived environment across \textit{landscape relevance} measured by inter-surrogate prediction discrepancy on a randomly sampled population, \textit{temporal and recurrence cues} captured by environment age and reuse frequency, and \textit{optimization quality} reflected by historical convergence performance.
Together, this multi-faceted state provides informative guidance for the coordinated controller to selectively reuse reliable and recurring historical knowledge while adapting the evolutionary search configuration to the new environment.
Crucially, all descriptors in $\mat{S}_k$ are normalized to be invariant to both objective scales and variable dimensions, directly addressing the fluctuating fitness ranges and varying dimensionalities encountered in SDDO. 
More details on the state representation are provided in Section~I of the Supplementary Material.

\begin{table}[t]
\centering
\scriptsize
\caption{Unified Action Space Definition in CHASE}
\label{tab:action_space}
\begin{tabular}{cccl}
\toprule
\textbf{Module} & \textbf{Action} & \textbf{Range} & \multicolumn{1}{c}{\textbf{Specification}} \\
\midrule
\multirow{4}{*}{\makecell{\textbf{Historical}\\\textbf{Knowledge}\\\textbf{Utilization}}}
& \multirow{4}{*}{$\vect{a}_k^{\text{KU}}$}
& \multirow{4}{*}{$[0,1]^{|\mathcal{A}|}$}
& \makecell[c]{
Step 1. Historical relevance scoring \\
$\{w_i\}_{i\in \mathcal{A}^{*}_k} $ 
} \\[3pt]
& & & \makecell[l]{Step 2. Knowledge reuse \\ 
                1) Surrogate enhancement: $M_k$\\
                2) Elite solution transfer: $\mat{P}_t$} \\
\midrule
\multirow{4}{*}{\makecell{\textbf{Evolutionary}\\\textbf{Search}\\\textbf{Configuration}}} 
& $a_k^{\text{M}}$ & $\{1,\dots,5\}$
& \makecell[l]{
1) DE/rand/1, 2) DE/best/1,\\
  3) DE/current-to-best/1,\\
  4) DE/rand/2, 5) DE/best/2} \\
\cmidrule[0.2pt]{2-4}
& $a_k^{\text{F}}$ & $[0,1]$ & Mutation scaling factor $F$ \\
\cmidrule[0.2pt]{2-4}
& $a_k^{\text{Cr}}$ & $[0,1]$ & Crossover probability $Cr$ \\
\bottomrule
\end{tabular}
\end{table}

\subsubsection{Action}
Given the state $\mat{S}_k$ under unknown drift, post-drift adaptation in environment $k$ must coordinate selective historical knowledge reuse with appropriate exploration and exploitation for rapid optima tracking and accumulate reliable knowledge to support adaptation in subsequent environments. 
To fulfill these coupled requirements, CHASE defines a unified action space $\mat{A}_k = \{\vect{a}_k^{\text{KU}}, a_k^{\text{M}}, a_k^{\text{F}}, a_k^{\text{Cr}}\}$, as summarized in \autoref{tab:action_space}, governing two interdependent modules.

\textbf{(i) Historical Knowledge Utilization:} In SDDO, knowledge from similar past environments can alleviate initial data sparsity and narrow the search space, making it ineffective to optimize a new environment from scratch. 
Specifically, $\vect{a}_k^{\text{KU}}$ governs selective knowledge utilization from high-level weighting to SDDEA execution in two sequential steps:
\begin{itemize}
    \item \textit{Step 1 (Assign historical weights):} The action assigns a reuse score to each environment in $\mathcal{A}$, from which the top-$\min(K,|\mathcal{A}|)$ highest-scoring environments are selected to form the relevant subset $\mathcal{A}^{*}_k$. 
    To balance historical transfer against optimization stability, the weight of the current environment is set to $w_k = \max(0.5,\, 1 - |\mathcal{A}| / L_{\max})$, which gradually unlocks historical reliance as the archive grows while ensuring that newly arrived streaming data retain at least 50\% influence. 
    The remaining budget $(1 - w_k)$ is then distributed across $\mathcal{A}^{*}_k$ in proportion to the corresponding entries of $\vect{a}_k^{\text{KU}}$ to obtain the historical weights $\{w_i\}_{i \in \mathcal{A}^{*}_k}$, while unselected environments receive zero weight.
    \item \textit{Step 2 (Knowledge reuse):} Guided by these action-induced weights, the SDDEA executes knowledge reuse to strengthen both surrogate modeling and population initialization for the newly emerged environment. 
    For \textit{surrogate enhancement}, the current surrogate $m_k$ is aggregated with the selected historical surrogates $\{m_i\}_{i \in \mathcal{A}^{*}_k}$ to form an enhanced surrogate $M_k = w_k m_k + \sum\nolimits_{i \in \mathcal{A}^{*}_k} w_i m_i$, which incorporates complementary landscape information to alleviate modeling distortion under sparse newly arrived data.
    Simultaneously, for \textit{elite solution transfer}, given population size $n_{\text{p}}$ and historical transfer ratio $r_{\text{h}}$, a transfer budget of $n_{\text{h}}=\lfloor r_{\text{h}} n_{\text{p}}\rfloor$ individuals is allocated across the archived populations in $\mathcal{A}^{*}_k$ in proportion to $\{w_i\}_{i \in \mathcal{A}^{*}_k}$, and the transferred top-ranked elites are combined with $(n_{\text{p}} - n_{\text{h}})$ newly sampled individuals to initialize $\mat{P}_t$. 
\end{itemize}
Through this two-step process, CHASE achieves rapid warm-start recovery from relevant regimes while preserving exploration diversity against premature convergence.

\textbf{(ii) Evolutionary Search Configuration:} Because both landscape complexity and the reliability of transferred historical knowledge vary substantially across environments and tasks, static search operators and parameters cannot sustain effective optima tracking. 
The action $a_k^{\text{M}}$ controls the mutation operator of the underlying DE optimizer by selecting from five strategies spanning global exploration (DE/rand/1 and DE/rand/2), balanced search (DE/current-to-best/1), and local exploitation (DE/best/1 and DE/best/2). 
Meanwhile, the actions $a_k^{\text{F}}$ and $a_k^{\text{Cr}}$ specify the mutation scaling factor $F$ and crossover probability $Cr$, regulating differential perturbation step size and offspring recombination for the current environment, respectively.

Issued jointly upon detecting environment $k$, $\mat{A}_k$ aligns subsequent evolutionary search with the enhanced surrogate $M_k$ and warm-started population $\mat{P}_t$, enabling strong exploitation when historical knowledge is highly relevant or broad exploration under dissimilar drifts.

\subsubsection{Transition}
Upon applying the joint action $\mat{A}_k$ in environment $k$, the streaming optimizer constructs the enhanced surrogate $M_k$ and initial population $\mat{P}_t$, updates the reuse records of the selected environments in $\mathcal{A}^{*}_k$, and evolves $\mat{P}_t$ on $M_k$ via DE under $\{a_k^{\text{M}}, a_k^{\text{F}}, a_k^{\text{Cr}}\}$ for $G_t$ generations, where $G_t$ denotes the remaining evolution generations at time step $t$ after deducting the lightweight probing overhead from the total budget.
At the end of the time step, the data, surrogate, evolved population, and associated convergence and probing statistics of environment $k$ are stored in $\mathcal{A}$, evicting the oldest entry when full. 
As the data stream continues, if no drift is detected, newly arrived data incrementally augment the current dataset and refine the current surrogate, while DE continues optimizing under the retained search configuration for the full budget $G_t=G$ generations and refreshing the entry of environment $k$ in $\mathcal{A}$. 
Once a drift is detected, environment $k$ concludes in $\mathcal{A}$, and the newly emerged environment $k+1$ builds a new surrogate from the incoming data, performs lightweight probing, and constructs the next state $\mat{S}_{k+1}$ together with the updated archive $\mathcal{A}$. 
Thus, each environment-level transition from $\mat{S}_k$ to $\mat{S}_{k+1}$ reflects both the drift dynamics of the external stream and the cumulative impact of prior controller decisions propagated through the archive.

\begin{figure*}
    \centering
    \includegraphics[width=\linewidth]{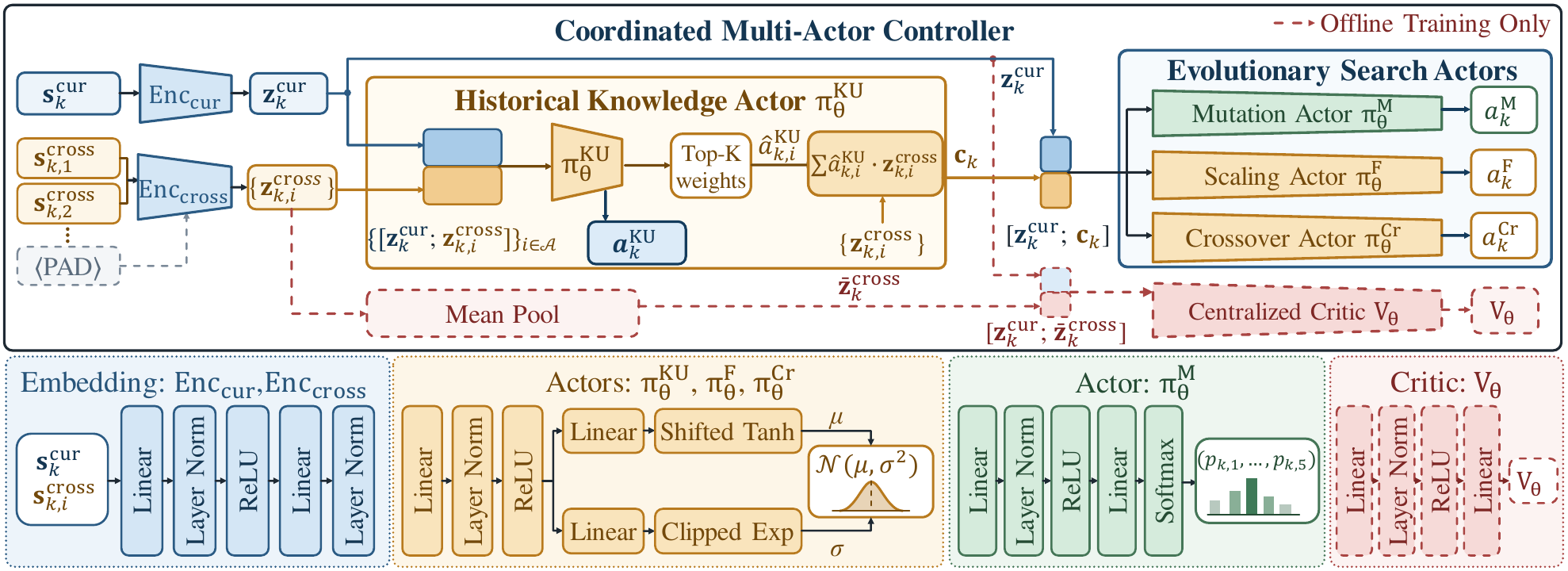}
    \caption{The architecture of the coordinated multi-actor controller.}
    \label{fig:controller}
\end{figure*}

\subsection{Coordinated Controller Architecture}
\label{sec:policy}
To realize the policy $\pi_\theta(\mathbf{A}_k | \mathbf{S}_k)$ for the formulated environment-level MDP, the controller requires mapping the state $\mathbf{S}_k = (\mathbf{s}_k^{\text{cur}}, \{\mathbf{s}_{k,i}^{\text{cross}}\}_{i \in \mathcal{A}})$ to the coupled hybrid action $\mathbf{A}_k = \{\vect{a}_k^{\text{KU}}, a_k^{\text{M}}, a_k^{\text{F}}, a_k^{\text{Cr}}\}$. 
As illustrated in \autoref{fig:controller}, CHASE implements this mapping via a cooperative multi-actor architecture paired with a centralized critic. 
Below, we first introduce the overall hierarchical coordination mechanism and then detail each architectural component.

\subsubsection{Hierarchical Multi-Actor Coordination}
In the post-drift adaptation of SDDEAs, historical knowledge utilization and evolutionary search follow a clear sequential dependency rather than operating as independent modules, as reused knowledge shapes the surrogate approximation landscape and warm-start initialization that govern subsequent search needs.
To mirror this dependency, CHASE adopts a hierarchical multi-actor coordination architecture, whose joint log-probability decomposes as follows:
\begin{equation}
\label{eq:joint_policy}
\begin{aligned}
    \log \pi_\theta(\mathbf{A}_k |\mathbf{S}_k)
    &= \log \pi_\theta^{\text{KU}}\!\big(\vect{a}_k^{\text{KU}}| \mathbf{S}_k\big) \\
    &+ \sum_{r \in \{\text{M}, \text{F}, \text{Cr}\}} \log \pi_\theta^{r}\!\big(a_k^{r} \mid \mathbf{S}_k,\, \vect{a}_k^{\text{KU}}\big),
\end{aligned}
\end{equation}
where the three search actors act conditionally independently based on the current environment state and the aggregated historical context induced by $\pi_\theta^{\text{KU}}$. 
This structure establishes bidirectional coupling tailored to post-drift adaptation: forward conditioning aligns evolutionary search operator and parameter choices with the reused knowledge, while offline training propagates gradients through the shared state encoders and updates $\pi_\theta^{\text{KU}}$ via the search outcome advantage, optimizing historical selection directly for long-term tracking performance rather than handcrafted similarity heuristics. Alongside the actors, a centralized critic $V_\theta$ estimates expected cross-environment returns from the current state and mean-pooled historical embeddings.
This branch provides an unbiased baseline during offline training and is discarded at deployment.

\subsubsection{State Embedding}
Because $\mathbf{s}_k^{\text{cur}}$ and $\mathbf{s}_{k,i}^{\text{cross}}$ differ in both semantics and dimensionality, CHASE projects them into a shared latent space via encoders $\operatorname{Enc}_{\text{cur}}$ and $\operatorname{Enc}_{\text{cross}}$:
\begin{equation}
\label{eq:encoding}
\begin{aligned}
    \mathbf{z}_k^{\text{cur}} &= \operatorname{Enc}_{\text{cur}}(\mathbf{s}_k^{\text{cur}}), \\
    \mathbf{z}_{k,i}^{\text{cross}} &= \operatorname{Enc}_{\text{cross}}(\mathbf{s}_{k,i}^{\text{cross}}), \quad i \in \mathcal{A}.
\end{aligned}
\end{equation}
Both encoders adopt layer-normalized feedforward networks to learn unified latent representations from the compact invariant descriptors, stabilizing feature distributions under sparse post-drift data and diverse landscapes. 
Crucially, all archived environments share the parameters of $\operatorname{Enc}_{\text{cross}}$, guaranteeing permutation equivariance and consistency as past environments accumulate.
For variable archive sizes, historical entries are padded to $L_{\max}$ with \texttt{<PAD>} tokens and masked out so that downstream modules ignore them.

\subsubsection{Historical Knowledge Actor}
Identifying transferable historical knowledge in SDDO requires explicitly modeling pairwise interactions between current and past environments.
To this end, $\pi_\theta^{\text{KU}}$ applies a shared cross-environment relevance network across all pairs $\{[\mathbf{z}_k^{\text{cur}};\, \mathbf{z}_{k,i}^{\text{cross}}]\}_{i \in \mathcal{A}}$, outputting a Gaussian relevance distribution $\mathcal{N}(\mu_{k,i}, \sigma_{k,i}^2)$, factorizing the first-stage policy across historical environments. 
During offline training, each score $a_{k,i}^{\text{KU}}$ is sampled from this distribution and clipped to $[0, 1]$ for weight assignment and streaming optimizer execution, whereas frozen deployment directly adopts the deterministic mean $\mu_{k,i}$. 
Selecting the top-$\min(K, |\mathcal{A}|)$ highest-scoring environments to obtain $\mathcal{A}_k^*$, CHASE normalizes their scores into relevant weights $\hat{a}_{k,i}^{\text{KU}}$ and aggregates the selected historical embeddings into a context $\mathbf{c}_k$:
\begin{equation}
\label{eq:context}
\begin{gathered}
    \pi_\theta^{\text{KU}}\!\big(\cdot \mid [\mathbf{z}_k^{\text{cur}};\, \mathbf{z}_{k,i}^{\text{cross}}]\big) = \mathcal{N}(\mu_{k,i}, \sigma_{k,i}^2), \\
    \hat{a}_{k,i}^{\text{KU}} = \frac{a_{k,i}^{\text{KU}}}{\sum_{j \in \mathcal{A}_k^*} a_{k,j}^{\text{KU}}}, \qquad
    \mathbf{c}_k = \sum_{j \in \mathcal{A}_k^*} \hat{a}_{k,j}^{\text{KU}}\,\mathbf{z}_{k,j}^{\text{cross}}.
\end{gathered}
\end{equation}
These relevant weights serve two coupled roles in post-drift adaptation. 
For knowledge reuse, they directly instantiate the historical weights driving surrogate enhancement and elite solution transfer. For subsequent search coordination, $\mathbf{c}_k$ informs the search actors of the reused historical knowledge while restricting aggregation to $\mathcal{A}_k^*$ suppresses irrelevant past noise.

\subsubsection{Evolutionary Search Actors}
To align evolutionary search with both the current optimization condition and the reused historical knowledge, CHASE concatenates $\mathbf{z}_k^{\text{cur}}$ and $\mathbf{c}_k$ into a unified representation $[\mathbf{z}_k^{\text{cur}};\, \mathbf{c}_k]$ for three independently parameterized search actors. 
Separating discrete mutation selection ($\pi_\theta^{\text{M}}$) from real-valued parameter configuration ($\pi_\theta^{\text{F}}, \pi_\theta^{\text{Cr}}$) avoids the combinatorial explosion of joint discretization and conflicting gradients across heterogeneous action types while coordinating all three search decisions around the same post-drift context without imposing an arbitrary sequential order. The three search sub-policies are defined as follows:
\begin{equation}
\label{eq:search_actors}
\begin{aligned}
    \pi_\theta^{\text{M}}\!\big(\cdot \mid [\mathbf{z}_k^{\text{cur}};\, \mathbf{c}_k]\big) &= \operatorname{Categorical}(p_{k,1}, \dots, p_{k,5}), \\
    \pi_\theta^{r}\!\big(\cdot \mid [\mathbf{z}_k^{\text{cur}};\, \mathbf{c}_k]\big) &= \mathcal{N}\!\big(\mu_k^{r},\, (\sigma_k^{r})^2\big), \quad r \in \{\text{F}, \text{Cr}\},
\end{aligned}
\end{equation}
where $(p_{k,1}, \dots, p_{k,5})$ are generated via softmax head over the five mutation strategies in \autoref{tab:action_space}. 
Moreover, $\pi_\theta^{\text{F}}$ and $\pi_\theta^{\text{Cr}}$ adopt the same Gaussian architecture as $\pi_\theta^{\text{KU}}$, whereas $\pi_\theta^{\text{M}}$ samples $a_k^{\text{M}}$ from the categorical distribution during offline training and deterministically selects the highest-probability operator at deployment.

\subsection{Controller Learning and Deployment}
\label{sec:training}
Directly training the controller solely from streaming data in SDDO is impractical because ground-truth objective values are unavailable for computing reliable reward feedback, and the limited number of drifts within a single stream precludes trial-and-error learning without degrading tracking performance.
Therefore, CHASE decouples policy learning from online optimization into two phases: offline training on simulated benchmarks and frozen zero-shot deployment on unseen optimization tasks.

\subsubsection{Scale-Invariant Feedback}
Designing an effective feedback signal for cross-task SDDO control faces two main challenges. 
First, objective scales vary markedly across problems and fluctuate across environments under drift, so directly using raw optimality gaps allows large-scale problems and environments to dominate policy updates and hinder generalization.
Second, evaluating only the final generation solution ignores the need for rapid post-drift recovery and fails to distinguish early-stage progress driven by historical warm-starting from late-stage convergence achieved through evolutionary search.

To incentivize both rapid recovery and sustained tracking in a scale-invariant manner, we employ a cumulative log-ratio reward $r_k$ during training, where the true objective $f_t$ and environment optimum $y_k^\star$ are accessible. 
Over the set of time steps $\mathcal{T}_k$ belonging to the environment $k$, $r_k$ is defined as follows:
\begin{equation}
\label{eq:reward}
\begin{aligned}
    r_k &= \log\!\left(\frac{\Delta_{0,k} + \epsilon}{\bar{\Delta}_k + \epsilon}\right), \quad
    \Delta_{0,k} = \min_{\mathbf{x} \in \tilde{\mathbf{D}}_{t_k}} \big|f_{t_k}(\mathbf{x}) - y_k^\star\big|, \\
    \bar{\Delta}_k &= \frac{1}{|\mathcal{T}_k|} \sum_{t \in \mathcal{T}_k} \left(\frac{1}{G_t} \sum_{g=1}^{G_t} \big|f_t(\mathbf{x}_{t,\text{best}}^{(g)}) - y_k^\star\big|\right),
\end{aligned}
\end{equation}
where $t_k$ is the onset time step of the environment $k$, $\mathbf{x}_{t,\text{best}}^{(g)}$ denotes the best-found solution at the generation $g$ of time step $t$, and $\epsilon = 10^{-5}$ ensures numerical stability.
Here, the log-ratio cancels multiplicative scale differences and compresses extreme values for stable updates, while averaging across all generations and time steps in $\bar{\Delta}_k$ favors rapid post-drift recovery and sustained tracking over late-stage convergence, directly promoting coordinated knowledge reuse and evolutionary search.

\subsubsection{Offline Training and Frozen Deployment}
During offline training, CHASE jointly optimizes all controller parameters $\theta$ across the training problem set $\mathcal{T}_{\text{train}}$ via proximal policy optimization (PPO)~\cite{schulman2017proximal}. 
Over $N_{\text{iter}}$ iterations, the controller collects environment-level mini-episodes of horizon $N_{\text{H}}$ in parallel across sampled SDDO problems from $\mathcal{T}_{\text{train}}$, where subsequent detected environments provide transitions with $\gamma$-discounted returns $\hat{R}_k$.
The parameters are updated over mini-batches for $N_{\text{ep}}$ epochs by maximizing the joint objective:
\begin{equation}
\label{eq:ppo}
    \mathcal{J}(\theta) = \hat{\mathbb{E}}_k \Big[
        \mathcal{L}_k^{\text{clip}}(\theta)
        - \beta\big(V_\theta(\mathbf{S}_k) - \hat{R}_k\big)^2
    \Big],
\end{equation}
where $\mathcal{L}_k^{\text{clip}}(\theta)$ denotes the objective bounded by threshold $\varepsilon_{\text{clip}}$ and evaluated via the policy in \autoref{eq:joint_policy}, and $\beta > 0$ weights the critic loss. 
The complete training details are provided in Section~II of the Supplementary Material.

Once offline training converges, the learned policy $\pi_\theta$ is frozen, while the centralized critic and offline reward computation are discarded. 
On unseen optimization tasks, CHASE executes a single deterministic forward pass of $\pi_\theta$ whenever a new environment is detected, directly producing reuse weights and evolutionary search configurations without ground-truth evaluation fine-tuning. 
Driven solely by scale- and dimension-invariant state descriptors, the frozen controller generalizes directly across unseen optimization problems.

\section{Experiments}
\label{sec:experiment}

\subsection{Experimental Setup}
\subsubsection{Training and Testing Benchmarks}
To rigorously evaluate out-of-distribution generalization, we construct disjoint training and testing suites from three dynamic optimization benchmarks. 
Specifically, the controller is trained exclusively on SDDObench, and the frozen policy is evaluated directly on $44$ unseen test instances from two external benchmarks (GMPB and DBG) never encountered during training:
\begin{itemize}
    \item \textbf{SDDObench}~\cite{zhong2024sddobench} is a benchmark tailored for SDDO and is used to generate the training problem set. It pairs eight objective functions (F1--F8), spanning multi-peak functions (F1--F3) and classical functions commonly used to evaluate SDDEAs (F4--F8), with five concept drifts (D1--D5) covering no drift (D1), sudden drift (D2), recurrent incremental drift (D3), recurrent sudden drift (D4), and recurrent incremental drift with noise (D5), we remove D1, resulting in $36$ training instances in total.
    \item \textbf{GMPB}~\cite{yazdani2022benchmarking} extends classical moving-peak problems with controllable structural and dynamic complexities, including non-separability via dynamic rotation, ill-conditioning, asymmetric and irregular peak geometries, and simultaneous shifts in peak heights, widths, and locations. 
    In the experiment, we generate $8$ test instances (F1--F8) spanning diverse landscape complexities.
    \item \textbf{DBG}~\cite{li2008benchmark} combines six heterogeneous base functions (F1--F6), namely, the rotated peak function (F1), composite Sphere (F2), Rastrigin (F3), Griewank (F4), and Ackley (F5) functions, and a hybrid composition function (F6), with six distinct environmental change types (D1--D6), covering small-step (D1), large-step (D2), random (D3), chaotic (D4), recurrent (D5), and noisy recurrent (D6) changes, producing $36$ test instances in total.
\end{itemize}

\subsubsection{Compared Baselines}
We compare CHASE with six state-of-the-art SDDEAs, including SAEF-1GP~\cite{luo2018surrogate}, DSE-MFS~\cite{yang2023data}, DETO~\cite{li2023data}, MLDE~\cite{zhang2024solving}, DASE~\cite{zhong2025data}, and TRACE-EA~\cite{zhong2026trace}, which are briefly described as follows:
\begin{itemize}
    \item \textbf{SAEF-1GP}~\cite{luo2018surrogate} is a surrogate-assisted evolutionary framework that explores radial basis function network (RBFN) and Gaussian process (GP) surrogates under single- and multi-population schemes, paired with an explicit memory that stores and reuses elite solutions from recent environments. 
    We adopted the single-population GP variant due to its superior performance.
    \item \textbf{DSE-MFS}~\cite{yang2023data} maintains a pool of surrogate models weighted by their prediction errors and transfers historical knowledge across environments through a multifactorial evolutionary search.
    \item \textbf{DETO}~\cite{li2023data} clusters surrogate parameters to identify relevant past environments and transfers promising solutions to assist optimization in new environments.
    \item \textbf{MLDE}~\cite{zhang2024solving} applies meta-learning across dynamic tasks to learn transferable GP surrogate initializations for rapid model adaptation under limited data.
    \item \textbf{DASE}~\cite{zhong2025data} introduces a hierarchical confidence drift detector to handle continuous data streams, coupled with a bounded archive and a similarity-weighted bi-level warm-start mechanism for optimizing new environments.
    \item \textbf{TRACE-EA}~\cite{zhong2026trace} incorporates a generalizable drift detector TRACE to identify concept drift across diverse stream distributions, serving as a plug-and-play detector paired with DASE's knowledge utilization mechanism.
\end{itemize}
Although the above algorithms provide various improvements to the development of SDDEAs, achieving successful results in dynamic environments with concept drift, they still rely on handcrafted mechanisms for historical knowledge utilization and evolutionary search.
In this study, we evaluate their performance under streaming environments characterized by unknown concept drifts.
To ensure a fair comparison, all competing methods receive the exact same passively arriving data stream with an identical number of samples.
Note that our proposed algorithm relies purely on passively sampled data, whereas SAEF-1GP, DETO, and MLDE originally rely on active sampling that queries the true objective function during optimization in each generation.
To adapt these active-query-based SDDEAs to the passive-query framework on SDDO, modifications were made to their algorithms.
Specifically, for SAEF-1GP, the surrogate is constructed only at the beginning of each optimization process of every time step, with iterative surrogate updates during evolution removed, consistent with~\cite{yang2023data}.
For DETO, evaluations of the best-found solutions using the true objective function are replaced with predictions from its surrogate model.
For MLDE, the online true evaluations of candidate infill solutions queried during the iterative optimization process are replaced with predictions from the surrogate model.

\subsubsection{Performance Metric}
We employ the dynamic tracking error ($E_{\text{DT}}$) to evaluate optimization performance over data streams:
\begin{equation}
\label{eq:edt}
    E_{\text{DT}} = \frac{1}{T} \sum_{t=1}^{T} E_{\text{DT}}^{(t)}, \qquad
    E_{\text{DT}}^{(t)} = \left| f_t(\vect{x}_{t}^{*}) - f_t(\vect{x}_t^{\star}) \right|,
\end{equation}
where $E_{\text{DT}}^{(t)}$ denotes the instantaneous tracking error at the time step $t$, $\vect{x}_{t}^{*}$ is the best-found solution of an algorithm at the time step $t$, and $\vect{x}_t^{\star}$ is the true global optimum of $f_t$.
A lower $E_{\text{DT}}$ indicates better optimization performance.

\subsubsection{Evaluation protocol}
For the fairness of the experiment, the experiment is set as follows for comparison.
For each instance, we create 60 environments, each containing a number of samples randomly chosen from $\{600,750,900\}$.
In each time step $t$, $|\tilde{\mat{D}}_t|=30$ arrives for the algorithm.
The number of evolution generation at each time step is set to $G=30$, and the population size is uniformly set to $n_{\text{p}}=100$.
Each problem is carried out 20 independent runs, and the average and standard deviation of these 20 runs are presented.
In addition, the Kruskal-Wallis test~\cite{kruskal1952use} is employed to assess whether there are statistically significant differences among the compared algorithms. 
When the omnibus test indicates a significant difference, a post hoc Dunn’s test~\cite{dunn1964multiple} with Bonferroni correction~\cite{bland1995multiple} is conducted to perform pairwise comparisons between CHASE and each competing method, adjusting the 
p-values to control the family-wise error rate under multiple testing.
The significance level is set to 0.05.
To indicate performance comparisons, we use ``$+$" to denote that CHASE outperforms a competing method, ``$\approx$" to indicate similar performance, and ``$-$" to denote underperformance.
For each problem instance, the best-performing algorithm is highlighted in \textbf{bold}.
The average rank of each algorithm across all problem instances is also provided in the table, offering a comprehensive comparison of their performance.

The experiments were conducted in an environment with the following specifications: AMD EPYC 9745 @ 2.40GHz, 192G of RAM, and an NVIDIA GeForce RTX 4080 SUPER GPU.
It is worth noting that all compared algorithms were either adopted from the official implementations provided by their original authors or reimplemented strictly according to respective original papers.

\subsubsection{Algorithmic Setup}
For state extraction, the probing stage uses a probe population of size $n_{\text{q}} = 20$ evolved for $G_{\text{q}} = \lfloor n_{\text{p}} / n_{\text{q}}\rfloor=5$ generations using DE/rand/1 based on $F=0.5$ and $Cr=0.9$. 
During offline training, the number of training iterations is set to $N_{\text{iter}} = 50$, and the mini-episode horizon $N_{\text{H}}$ is set to the maximum number of environments per stream. All controller parameters $\theta$ are jointly optimized using Adam with a learning rate of $3 \times 10^{-4}$. For PPO updates, the number of epochs is set to $N_{\text{ep}} = 3$, while the discount factor $\gamma$, clipping threshold $\varepsilon_{\text{clip}}$, and value loss coefficient $\beta$ are set to $0.99$, $0.2$, and $0.5$, respectively. 
For the underlying evolutionary optimizer, all parameter settings follow TRACE~\cite{zhong2026trace}.

\subsection{Performance Comparison}

\begin{table*}[t]\scriptsize
\centering
\setlength{\aboverulesep}{0pt}\setlength{\belowrulesep}{0pt}
\caption{Comparison results of $E_{\text{DT}}$ (Mean $\pm$ Std) on GMPB and DBG. The best results are highlighted in \textbf{bold}.}
\label{tab:sddea_comparison}
{
\resizebox{\textwidth}{!}{
\begin{tabular}{l|l|c|c|c|c|c|c|>{\columncolor{leadcol}}c}
\toprule
\multicolumn{2}{c|}{Instance} & SAEF-1GP & DSE-MFS & DETO & MLDE& DASE & TRACE-EA & CHASE \\ 
\midrule
\multirow{8}{*}{GMPB} & F1 & 2.43e+02$\pm$1.23e+01 ($+$) & 1.69e+02$\pm$2.36e+01 ($+$) & 1.13e+03$\pm$1.10e+01 ($+$) & 2.50e+02$\pm$3.07e+01 ($+$) & 1.82e+02$\pm$4.15e+01 ($+$) & 1.38e+02$\pm$1.94e+01 ($+$) & \textbf{1.15e+02$\pm$1.24e+00} \\ \cline{2-9}
& F2 & 3.09e+02$\pm$7.62e+01 ($+$) & 1.91e+02$\pm$3.24e+01 ($+$) & 1.31e+03$\pm$1.13e+01 ($+$) & 2.86e+02$\pm$6.59e+01 ($+$) & 1.85e+02$\pm$1.06e+01 ($+$) & 1.34e+02$\pm$1.75e+01 ($+$) & \textbf{1.15e+02$\pm$5.03e+00} \\ \cline{2-9}
& F3 & 1.89e+02$\pm$1.11e+02 ($\approx$) & 1.42e+02$\pm$1.69e+01 ($\approx$) & 1.47e+03$\pm$1.87e+01 ($+$) & 1.74e+02$\pm$3.93e+01 ($+$) & 2.03e+02$\pm$4.35e+01 ($+$) & 1.78e+02$\pm$7.26e+01 ($\approx$) & \textbf{1.31e+02$\pm$1.60e+00} \\ \cline{2-9}
& F4 & 1.74e+02$\pm$2.02e+01 ($+$) & 1.25e+02$\pm$7.25e+00 ($+$) & 1.62e+02$\pm$1.40e+01 ($+$) & 1.77e+02$\pm$3.52e+00 ($+$) & 1.30e+02$\pm$9.61e+00 ($+$) & 1.21e+02$\pm$8.79e+00 ($+$) & \textbf{1.04e+02$\pm$2.65e+00} \\ \cline{2-9}
& F5 & 1.63e+02$\pm$1.13e+01 ($+$) & 1.41e+02$\pm$1.70e+01 ($+$) & 1.51e+02$\pm$9.40e+00 ($+$) & 1.79e+02$\pm$3.92e+00 ($+$) & 1.38e+02$\pm$3.51e+00 ($+$) & 1.13e+02$\pm$1.38e+01 ($+$) & \textbf{9.48e+01$\pm$4.46e+00} \\ \cline{2-9}
& F6 & 4.13e+02$\pm$1.62e+01 ($+$) & 3.89e+02$\pm$6.01e+00 ($+$) & 3.17e+02$\pm$1.76e+01 ($+$) & 4.70e+02$\pm$1.28e+01 ($+$) & 3.27e+02$\pm$2.78e+01 ($+$) & 2.99e+02$\pm$2.95e+01 ($+$) & \textbf{2.44e+02$\pm$1.20e+01} \\ \cline{2-9}
& F7 & 1.71e+02$\pm$1.74e+01 ($+$) & 1.73e+02$\pm$2.96e+01 ($+$) & 1.40e+02$\pm$4.15e+01 ($+$) & 2.05e+02$\pm$4.40e+01 ($+$) & 1.75e+02$\pm$5.66e+01 ($+$) & 1.32e+02$\pm$4.55e+01 ($+$) & \textbf{9.25e+01$\pm$1.03e+00} \\ \cline{2-9}
& F8 & 2.31e+02$\pm$7.35e+01 ($+$) & 1.83e+02$\pm$3.60e+01 ($\approx$) & 1.04e+03$\pm$1.38e+01 ($+$) & 3.17e+02$\pm$6.25e+01 ($+$) & \textbf{1.25e+02$\pm$3.40e+01} ($-$) & 1.85e+02$\pm$6.43e+01 ($\approx$) & 1.59e+02$\pm$5.75e+00 \\ 
\midrule
\multirow{36}{*}{DBG} & F1D1 & 6.41e+01$\pm$1.21e+00 ($+$) & 5.96e+01$\pm$2.99e+00 ($\approx$) & 1.60e+02$\pm$1.93e+00 ($+$) & 6.18e+01$\pm$5.01e-01 ($+$) & 6.35e+01$\pm$4.79e-01 ($+$) & 6.03e+01$\pm$1.15e+00 ($\approx$) & \textbf{5.90e+01$\pm$1.69e+00} \\ \cline{2-9} 
& F1D2 & 6.11e+01$\pm$1.25e+00 ($+$) & 6.13e+01$\pm$1.13e+00 ($+$) & 9.27e+01$\pm$6.02e-01 ($+$) & 5.86e+01$\pm$2.05e+00 ($+$) & 5.89e+01$\pm$1.27e+00 ($+$) & 5.89e+01$\pm$2.08e+00 ($+$) & \textbf{5.57e+01$\pm$1.37e+00} \\ \cline{2-9}
& F1D3 & 5.98e+01$\pm$1.46e+00 ($+$) & 5.83e+01$\pm$2.30e+00 ($+$) & 1.20e+02$\pm$6.76e-01 ($+$) & 5.70e+01$\pm$1.36e+00 ($+$) & 5.64e+01$\pm$4.18e-01 ($+$) & 5.57e+01$\pm$2.17e+00 ($+$) & \textbf{5.02e+01$\pm$6.57e-01} \\ \cline{2-9}
& F1D4 & 5.50e+01$\pm$3.53e-02 ($+$) & 5.43e+01$\pm$2.44e-02 ($+$) & 1.14e+02$\pm$3.75e-02 ($+$) & 5.37e+01$\pm$3.97e-01 ($+$) & 5.26e+01$\pm$7.41e-02 ($+$) & 5.14e+01$\pm$5.00e-02 ($+$) & \textbf{4.91e+01$\pm$1.87e+00} \\ \cline{2-9}
& F1D5 & 5.30e+01$\pm$1.53e-01 ($+$) & 5.14e+01$\pm$5.88e-02 ($+$) & 1.70e+02$\pm$1.75e-01 ($+$) & 4.98e+01$\pm$2.23e+00 ($+$) & 5.24e+01$\pm$5.52e-02 ($+$) & 4.80e+01$\pm$2.04e-01 ($+$) & \textbf{3.96e+01$\pm$9.00e-01} \\ \cline{2-9}
& F1D6 & 5.40e+01$\pm$1.35e-01 ($+$) & 5.16e+01$\pm$5.27e-01 ($+$) & 1.64e+02$\pm$1.93e-01 ($+$) & 4.87e+01$\pm$4.55e-01 ($+$) & 5.29e+01$\pm$4.35e-01 ($+$) & 4.83e+01$\pm$8.20e-01 ($+$) & \textbf{4.24e+01$\pm$1.54e+00} \\ \cline{2-9}
& F2D1 & 8.90e+02$\pm$3.39e+01 ($+$) & 7.76e+02$\pm$8.91e-01 ($+$) & 1.87e+03$\pm$6.65e+00 ($+$) & 1.61e+03$\pm$3.22e+02 ($+$) & 4.89e+02$\pm$8.61e-01 ($+$) & 4.60e+02$\pm$2.07e+00 ($+$) & \textbf{4.44e+02$\pm$1.59e+01} \\ \cline{2-9}
& F2D2 & 8.88e+02$\pm$1.24e+01 ($+$) & 7.83e+02$\pm$8.54e-01 ($+$) & 9.95e+02$\pm$5.51e+00 ($+$) & 1.61e+03$\pm$3.21e+02 ($+$) & 4.89e+02$\pm$7.30e-01 ($+$) & 4.65e+02$\pm$1.51e+00 ($+$) & \textbf{4.46e+02$\pm$1.75e+01} \\ \cline{2-9}
& F2D3 & 8.84e+02$\pm$3.70e+01 ($+$) & 7.79e+02$\pm$6.67e+00 ($+$) & 1.36e+03$\pm$3.08e+00 ($+$) & 1.84e+03$\pm$2.11e+00 ($+$) & 4.90e+02$\pm$1.77e+00 ($+$) & 4.64e+02$\pm$1.00e+00 ($+$) & \textbf{4.40e+02$\pm$1.42e+01} \\ \cline{2-9}
& F2D4 & 8.45e+02$\pm$2.14e+00 ($+$) & 6.52e+02$\pm$1.41e+00 ($+$) & \textbf{9.32e+01$\pm$1.50e-01} ($-$) & 1.42e+03$\pm$1.15e+02 ($+$) & 4.33e+02$\pm$6.75e+00 ($+$) & 3.90e+02$\pm$4.73e+00 ($+$) & 3.20e+02$\pm$9.24e+00 \\ \cline{2-9}
& F2D5 & 9.01e+02$\pm$4.12e+01 ($+$) & 7.76e+02$\pm$4.36e+00 ($+$) & 1.14e+03$\pm$1.10e+00 ($+$) & 1.79e+03$\pm$7.56e+01 ($+$) & 4.78e+02$\pm$4.83e+00 ($+$) & 4.58e+02$\pm$1.49e+00 ($+$) & \textbf{4.39e+02$\pm$6.61e+00} \\ \cline{2-9}
& F2D6 & 8.90e+02$\pm$2.93e+01 ($+$) & 7.79e+02$\pm$2.20e+00 ($+$) & 1.45e+03$\pm$2.66e+00 ($+$) & 1.75e+03$\pm$1.06e+02 ($+$) & 4.81e+02$\pm$3.70e+00 ($+$) & 4.59e+02$\pm$1.93e+00 ($+$) & \textbf{4.40e+02$\pm$1.17e+01} \\ \cline{2-9}
& F3D1 & 1.34e+03$\pm$2.43e+01 ($+$) & 1.25e+03$\pm$3.21e+00 ($+$) & \textbf{9.29e+02$\pm$1.57e+00} ($-$) & 2.15e+03$\pm$3.25e+01 ($+$) & 1.02e+03$\pm$2.72e+00 ($+$) & 1.01e+03$\pm$4.40e+00 ($\approx$) & 1.00e+03$\pm$2.33e+01 \\ \cline{2-9}
& F3D2 & 1.34e+03$\pm$2.14e+01 ($+$) & 1.25e+03$\pm$3.97e+00 ($+$) & 1.12e+03$\pm$2.76e+00 ($+$) & 2.14e+03$\pm$3.69e+01 ($+$) & 1.03e+03$\pm$6.30e+00 ($+$) & 1.01e+03$\pm$4.00e+00 ($+$) & \textbf{9.87e+02$\pm$1.64e+01} \\ \cline{2-9}
& F3D3 & 1.35e+03$\pm$5.23e+00 ($+$) & 1.26e+03$\pm$5.99e+00 ($+$) & 1.61e+03$\pm$2.33e+00 ($+$) & 2.16e+03$\pm$2.81e+00 ($+$) & 1.02e+03$\pm$5.52e+00 ($+$) & 1.01e+03$\pm$6.60e+00 ($+$) & \textbf{9.95e+02$\pm$1.48e+01} \\ \cline{2-9}
& F3D4 & 1.31e+03$\pm$5.06e+00 ($+$) & 1.15e+03$\pm$2.25e+00 ($+$) & 1.49e+03$\pm$2.33e+00 ($+$) & 1.92e+03$\pm$4.95e+01 ($+$) & 9.86e+02$\pm$6.81e+00 ($+$) & 9.47e+02$\pm$6.07e+00 ($+$) & \textbf{8.99e+02$\pm$1.85e+01} \\ \cline{2-9}
& F3D5 & 1.34e+03$\pm$1.04e+01 ($+$) & 1.25e+03$\pm$2.59e+00 ($+$) & 1.14e+03$\pm$1.35e-01 ($+$) & 2.16e+03$\pm$1.63e+00 ($+$) & 1.02e+03$\pm$2.60e+00 ($+$) & 1.00e+03$\pm$2.49e+00 ($\approx$) & \textbf{9.90e+02$\pm$4.25e+01} \\ \cline{2-9}
& F3D6 & 1.35e+03$\pm$3.04e+01 ($+$) & 1.26e+03$\pm$7.70e-01 ($+$) & 1.54e+03$\pm$1.43e+00 ($+$) & 2.16e+03$\pm$3.06e+00 ($+$) & 1.02e+03$\pm$4.69e+00 ($+$) & 1.01e+03$\pm$4.13e+00 ($+$) & \textbf{9.80e+02$\pm$3.24e+01} \\ \cline{2-9}
& F4D1 & 9.37e+02$\pm$2.70e+01 ($+$) & 8.26e+02$\pm$4.92e+00 ($+$) & 1.78e+03$\pm$7.61e+00 ($+$) & 1.64e+03$\pm$3.14e+02 ($+$) & 5.47e+02$\pm$8.45e-01 ($+$) & 5.24e+02$\pm$2.61e+00 ($+$) & \textbf{5.00e+02$\pm$1.83e+01} \\ \cline{2-9}
& F4D2 & 9.46e+02$\pm$3.10e+01 ($+$) & 8.28e+02$\pm$1.71e+00 ($+$) & 9.07e+02$\pm$2.16e+00 ($+$) & 1.63e+03$\pm$3.13e+02 ($+$) & 5.48e+02$\pm$6.95e-01 ($+$) & 5.25e+02$\pm$1.31e+00 ($+$) & \textbf{5.06e+02$\pm$6.94e+00} \\ \cline{2-9}
& F4D3 & 9.28e+02$\pm$3.08e+01 ($+$) & 8.24e+02$\pm$5.04e+00 ($+$) & 1.78e+03$\pm$4.35e+00 ($+$) & 1.86e+03$\pm$3.12e+00 ($+$) & 5.49e+02$\pm$1.76e+00 ($+$) & 5.24e+02$\pm$6.79e-01 ($+$) & \textbf{5.04e+02$\pm$1.21e+01} \\ \cline{2-9}
& F4D4 & 8.91e+02$\pm$3.43e+00 ($+$) & 7.05e+02$\pm$2.06e+00 ($+$) & \textbf{1.66e+02$\pm$6.32e-01} ($-$) & 1.46e+03$\pm$1.18e+02 ($+$) & 4.94e+02$\pm$6.50e+00 ($+$) & 4.51e+02$\pm$3.04e+00 ($+$) & 3.85e+02$\pm$1.64e+01 \\ \cline{2-9}
& F4D5 & 9.33e+02$\pm$1.42e+01 ($+$) & 8.25e+02$\pm$1.37e+00 ($+$) & 1.27e+03$\pm$1.11e+00 ($+$) & 1.81e+03$\pm$7.31e+01 ($+$) & 5.37e+02$\pm$4.64e+00 ($+$) & 5.17e+02$\pm$1.39e+00 ($+$) & \textbf{5.00e+02$\pm$1.71e+01} \\ \cline{2-9}
& F4D6 & 9.45e+02$\pm$2.40e+01 ($+$) & 8.27e+02$\pm$2.17e+00 ($+$) & 1.07e+03$\pm$1.89e+00 ($+$) & 1.86e+03$\pm$5.78e+00 ($+$) & 5.41e+02$\pm$3.49e+00 ($+$) & 5.19e+02$\pm$3.59e-01 ($+$) & \textbf{5.00e+02$\pm$6.47e+00} \\ \cline{2-9}
& F5D1 & 1.74e+03$\pm$3.01e+01 ($+$) & 1.70e+03$\pm$1.93e+00 ($+$) & 1.94e+03$\pm$8.40e+00 ($+$) & 2.00e+03$\pm$8.99e+00 ($+$) & 1.46e+03$\pm$2.80e+00 ($+$) & 1.38e+03$\pm$4.45e+00 ($+$) & \textbf{1.31e+03$\pm$3.93e+01} \\ \cline{2-9}
& F5D2 & 1.75e+03$\pm$2.25e+01 ($+$) & 1.70e+03$\pm$4.79e+00 ($+$) & \textbf{1.27e+03$\pm$4.40e+00} ($-$) & 2.00e+03$\pm$6.57e-01 ($+$) & 1.46e+03$\pm$3.21e+00 ($+$) & 1.38e+03$\pm$2.00e+00 ($+$) & 1.32e+03$\pm$3.76e+01 \\ \cline{2-9}
& F5D3 & 1.75e+03$\pm$2.04e+01 ($+$) & 1.70e+03$\pm$3.52e+00 ($+$) & \textbf{1.00e+03$\pm$1.93e+00} ($-$) & 2.00e+03$\pm$1.47e+00 ($+$) & 1.46e+03$\pm$1.72e+00 ($+$) & 1.38e+03$\pm$5.03e+00 ($+$) & 1.31e+03$\pm$3.74e+01 \\ \cline{2-9}
& F5D4 & 1.72e+03$\pm$1.77e+00 ($+$) & 1.60e+03$\pm$3.26e+00 ($+$) & 1.01e+03$\pm$6.90e-01 ($\approx$) & 1.94e+03$\pm$2.79e+01 ($+$) & 1.38e+03$\pm$2.66e+01 ($+$) & 1.22e+03$\pm$7.31e+00 ($+$) & \textbf{9.96e+02$\pm$3.65e+01} \\ \cline{2-9}
& F5D5 & 1.76e+03$\pm$2.43e+01 ($+$) & 1.69e+03$\pm$3.16e+00 ($+$) & 1.82e+03$\pm$6.25e-01 ($+$) & 1.96e+03$\pm$3.05e+01 ($+$) & 1.42e+03$\pm$1.32e+01 ($+$) & 1.35e+03$\pm$6.03e+00 ($+$) & \textbf{1.27e+03$\pm$4.10e+01} \\ \cline{2-9}
& F5D6 & 1.75e+03$\pm$5.02e+00 ($+$) & 1.69e+03$\pm$4.19e+00 ($+$) & 1.56e+03$\pm$1.76e+00 ($+$) & 1.97e+03$\pm$2.45e+01 ($+$) & 1.42e+03$\pm$1.06e+01 ($+$) & 1.36e+03$\pm$2.75e+00 ($+$) & \textbf{1.29e+03$\pm$5.08e+01} \\ \cline{2-9}
& F6D1 & 1.46e+03$\pm$1.17e+01 ($+$) & 1.38e+03$\pm$4.99e+00 ($+$) & 1.78e+03$\pm$1.02e+00 ($+$) & 2.09e+03$\pm$2.40e+01 ($+$) & 1.15e+03$\pm$9.47e-01 ($+$) & 1.13e+03$\pm$8.14e+00 ($\approx$) & \textbf{1.12e+03$\pm$1.82e+01} \\ \cline{2-9}
& F6D2 & 1.47e+03$\pm$3.11e+01 ($+$) & 1.38e+03$\pm$4.23e+00 ($+$) & 1.70e+03$\pm$3.02e+00 ($+$) & 2.11e+03$\pm$1.95e+00 ($+$) & 1.15e+03$\pm$1.94e+00 ($\approx$) & 1.13e+03$\pm$4.87e+00 ($\approx$) & \textbf{1.12e+03$\pm$5.11e+01} \\ \cline{2-9}
& F6D3 & 1.46e+03$\pm$2.02e+01 ($+$) & 1.38e+03$\pm$5.49e+00 ($+$) & 1.48e+03$\pm$4.29e+00 ($+$) & 2.10e+03$\pm$3.80e+00 ($+$) & 1.15e+03$\pm$1.80e+00 ($\approx$) & 1.13e+03$\pm$7.06e+00 ($\approx$) & \textbf{1.12e+03$\pm$4.91e+01} \\ \cline{2-9}
& F6D4 & 1.42e+03$\pm$7.17e+00 ($+$) & 1.26e+03$\pm$1.08e+01 ($+$) & 1.96e+03$\pm$6.45e-01 ($+$) & 1.95e+03$\pm$6.43e+00 ($+$) & 1.06e+03$\pm$2.38e+01 ($+$) & 1.00e+03$\pm$4.93e+00 ($+$) & \textbf{8.93e+02$\pm$1.46e+01} \\ \cline{2-9}
& F6D5 & 1.45e+03$\pm$1.41e+01 ($+$) & 1.38e+03$\pm$7.87e-01 ($+$) & 1.31e+03$\pm$2.25e-01 ($+$) & 2.11e+03$\pm$5.19e+00 ($+$) & 1.13e+03$\pm$1.46e+01 ($\approx$) & 1.13e+03$\pm$2.77e+00 ($\approx$) & \textbf{1.13e+03$\pm$1.80e+01} \\ \cline{2-9}
& F6D6 & 1.46e+03$\pm$1.89e+01 ($+$) & 1.38e+03$\pm$3.67e+00 ($+$) & 1.50e+03$\pm$1.38e+00 ($+$) & 2.10e+03$\pm$2.81e+00 ($+$) & 1.14e+03$\pm$9.49e+00 ($\approx$) & 1.12e+03$\pm$6.25e+00 ($\approx$) & \textbf{1.12e+03$\pm$4.47e+01} \\ \midrule
\rowcolor{bandbg}
\multicolumn{2}{c|}{$+/{\approx}/-$} & 43/1/0 & 41/3/0 & 38/1/5 & 44/0/0 & 39/4/1 & 34/10/0 & N/A \\ \cline{3-9}
\rowcolor{bandbg}
\multicolumn{2}{c|}{Average Rank} & 6 (5.43) & 4 (4.20) & 5 (5.25) & 7 (6.25) & 3 (3.42) & 2 (2.27) & \textbf{1 (1.17)} \\
\bottomrule
\end{tabular}
}
}
\end{table*}

\begin{figure*}[t]
    \centering
    \subfloat[DBG F1 D1\label{fig:DBG-F1D1}]{
        \includegraphics[width=0.3\textwidth]{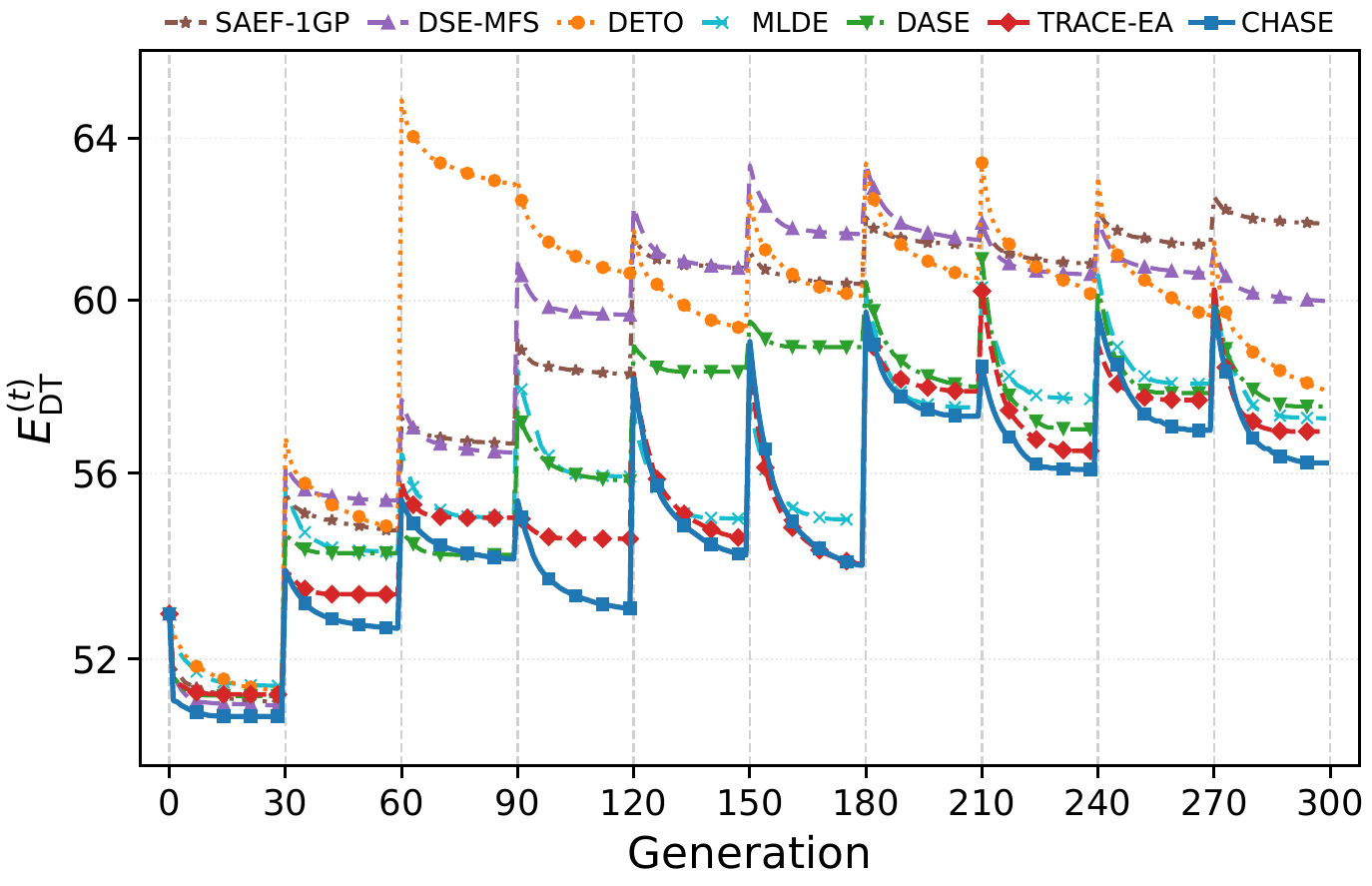}
    }
    \subfloat[DBG F1 D2\label{fig:DBG-F1D2}]{
        \includegraphics[width=0.3\textwidth]{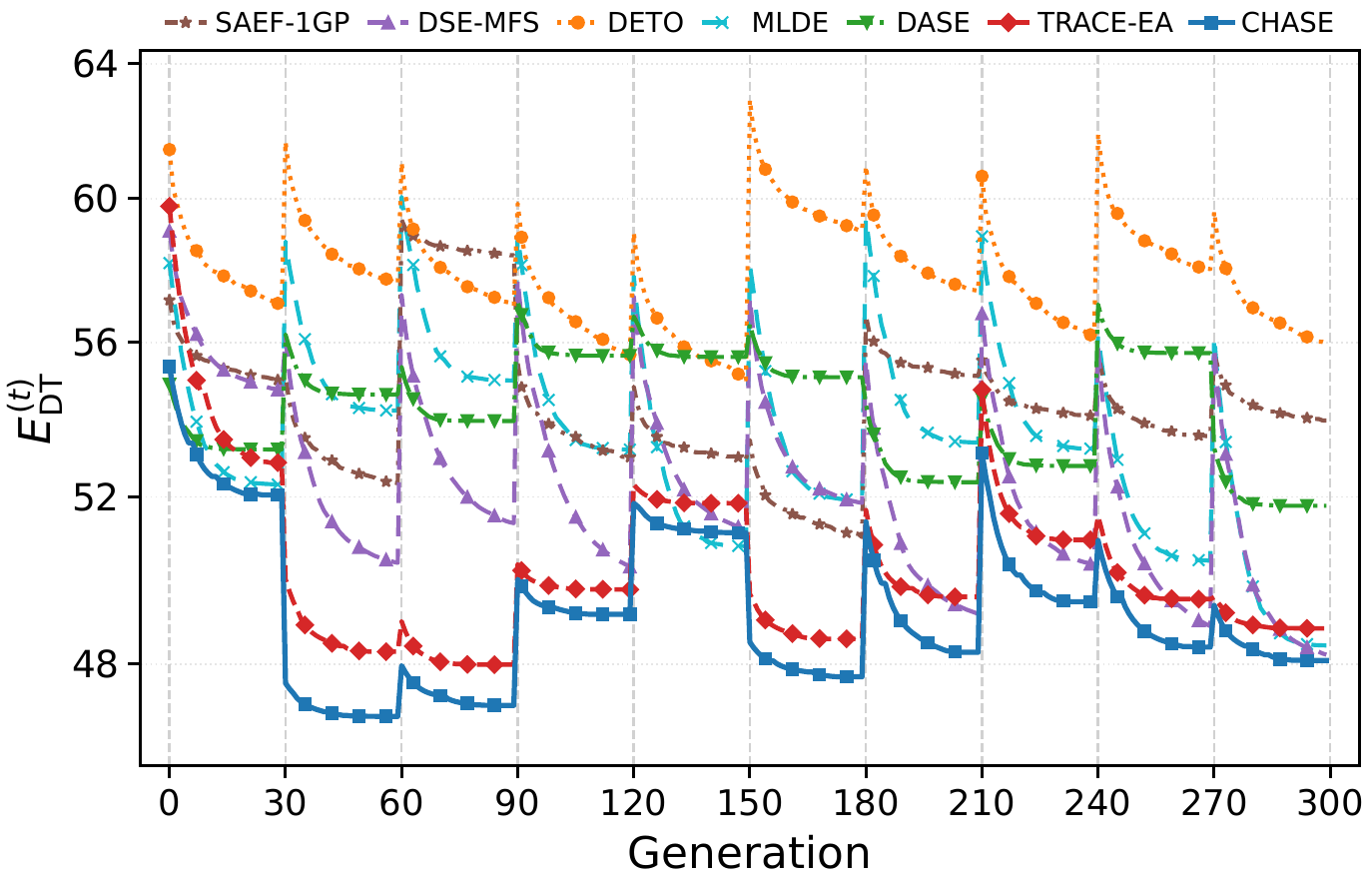}
    }
    \subfloat[DBG F1 D3\label{fig:DBG-F1D3}]{
        \includegraphics[width=0.3\textwidth]{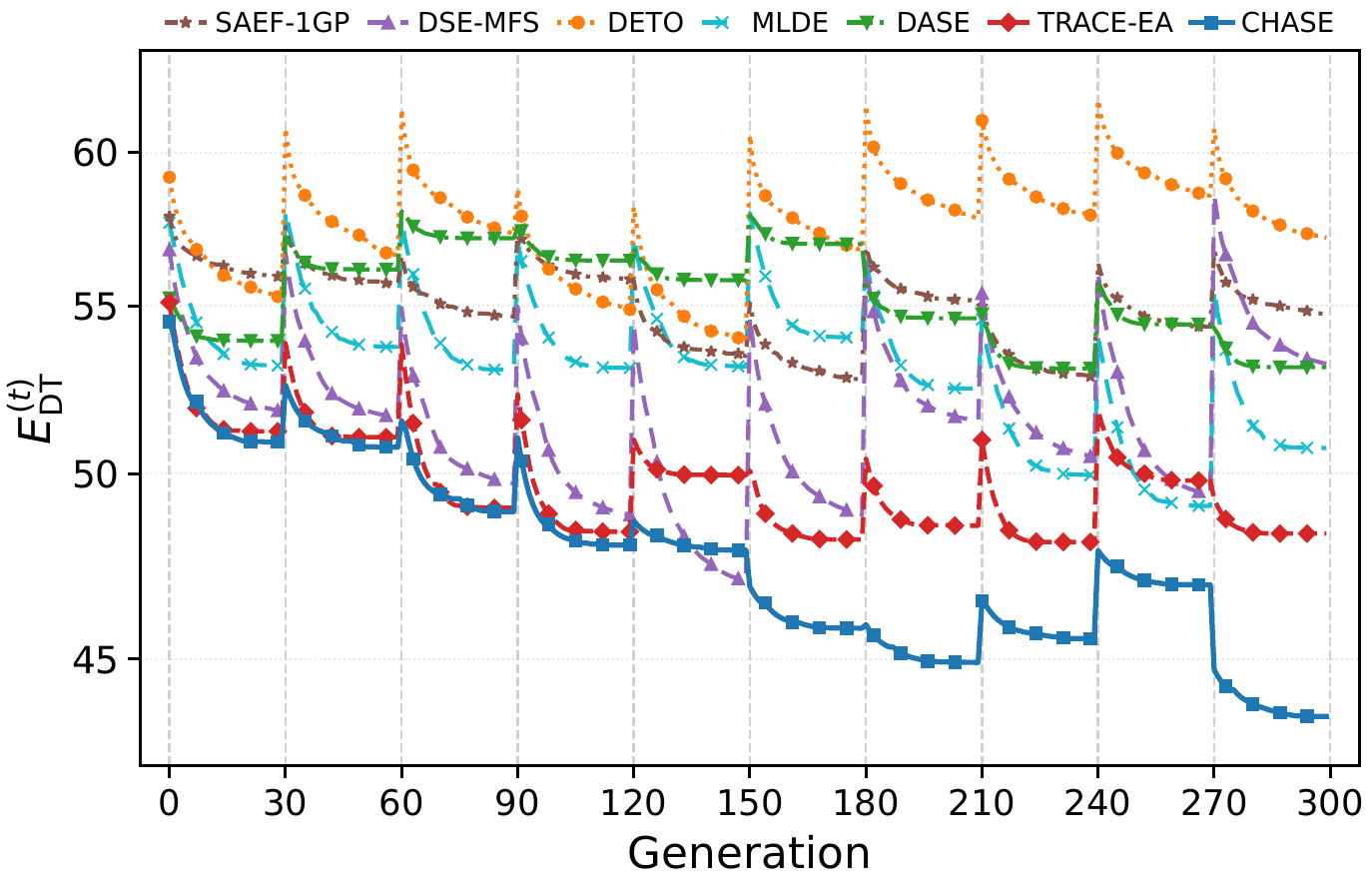}
    }\vspace{-3mm}
    \subfloat[DBG F1 D4\label{fig:DBG-F1D4}]{
        \includegraphics[width=0.3\textwidth]{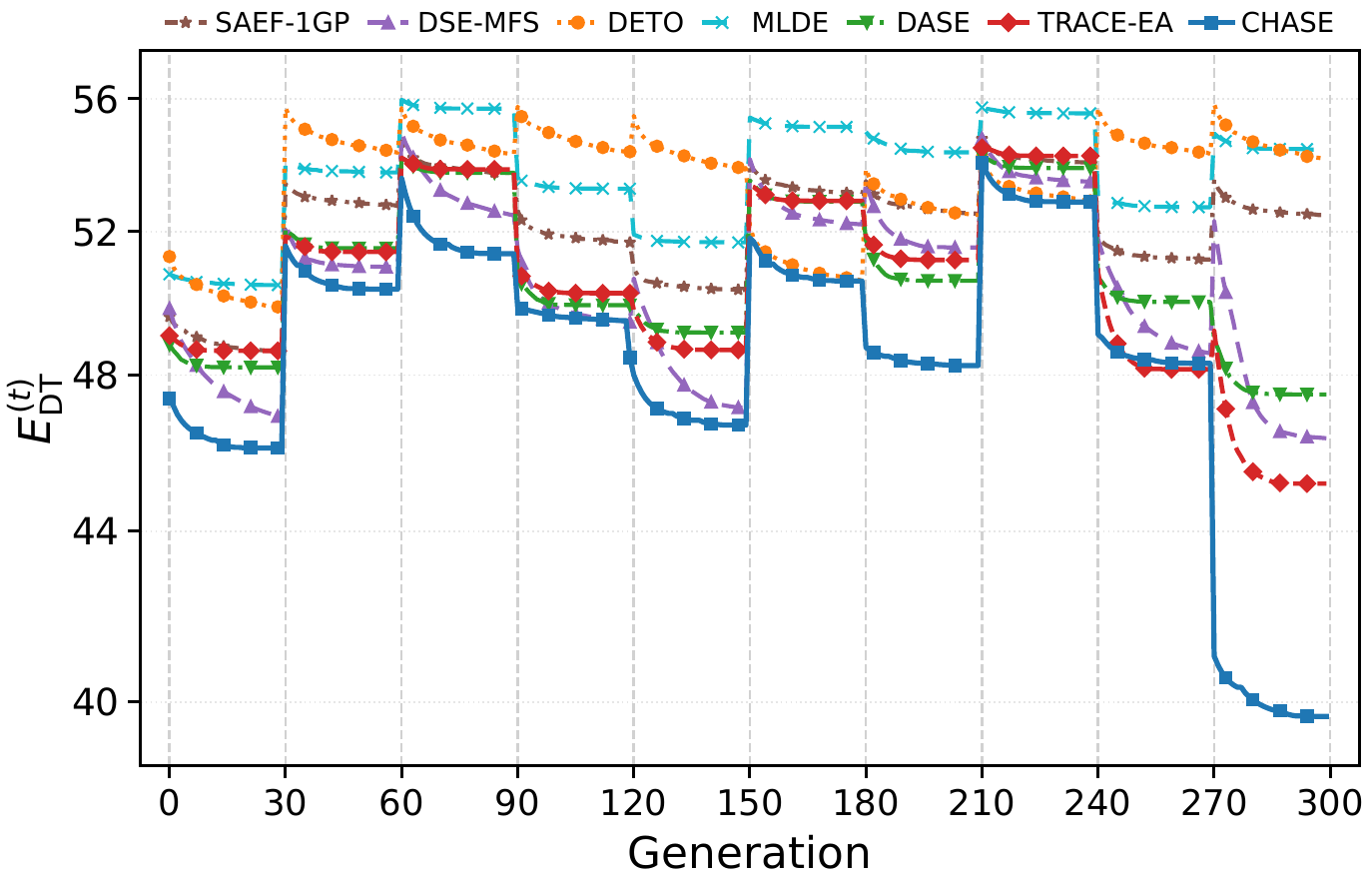}
    }
    \subfloat[DBG F1 D5\label{fig:DBG-F1D5}]{
        \includegraphics[width=0.3\textwidth]{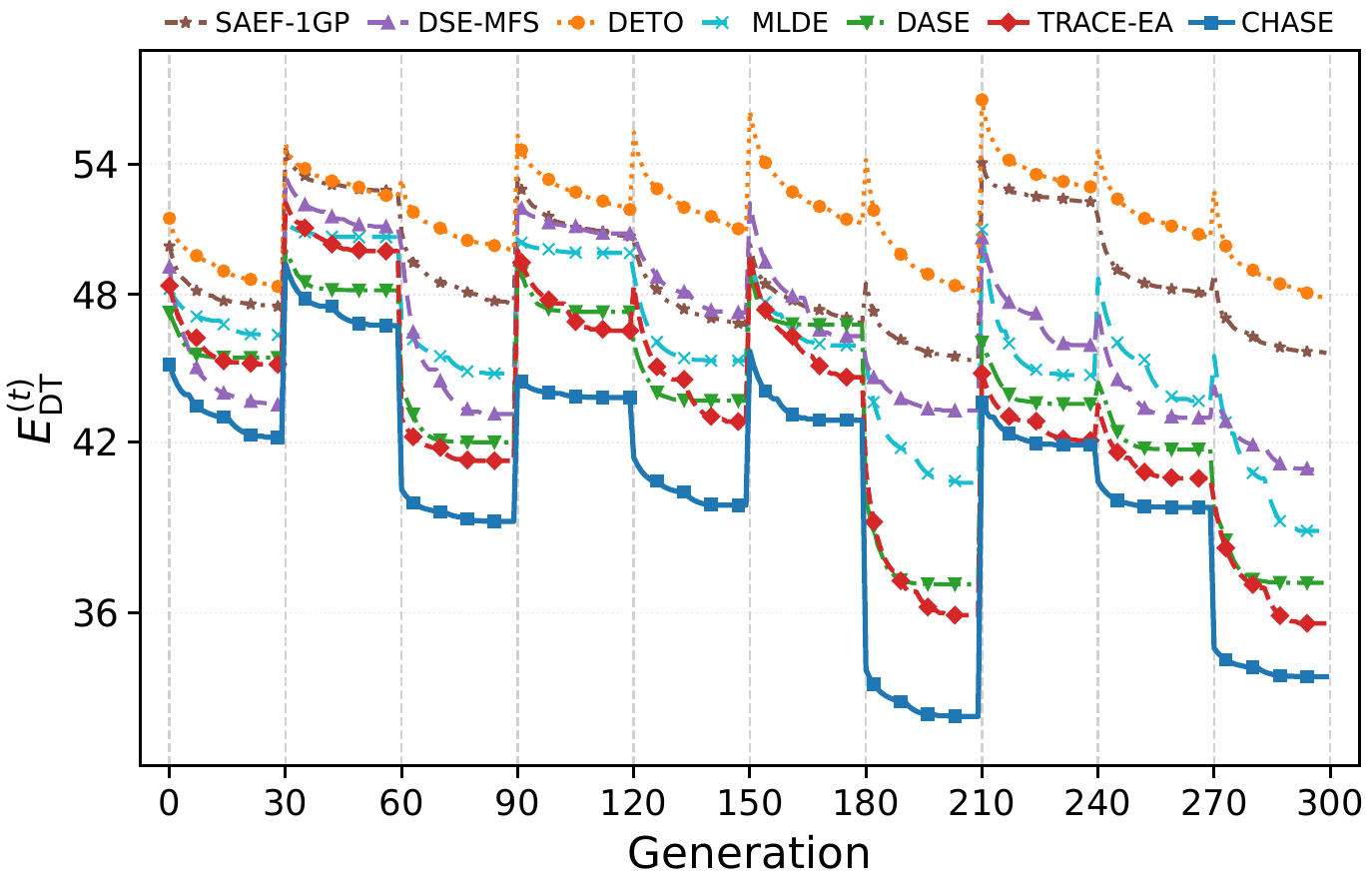}
    }
    \subfloat[DBG F1 D6\label{fig:DBG-F1D6}]{
        \includegraphics[width=0.3\textwidth]{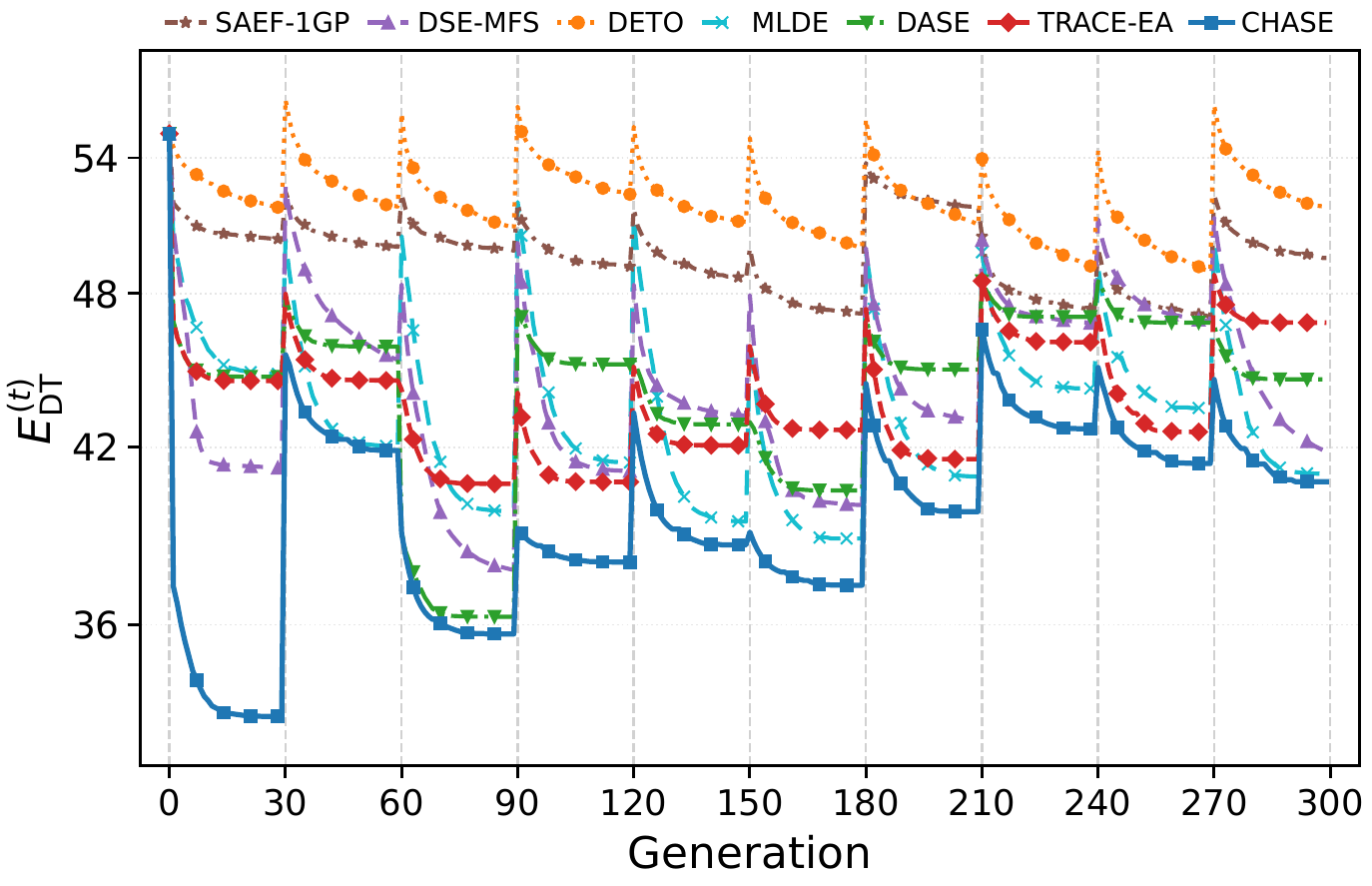}
    }\vspace{-3mm}
    \subfloat[GMPB F1 \label{fig:GMPB-F1}]{
        \includegraphics[width=0.3\textwidth]{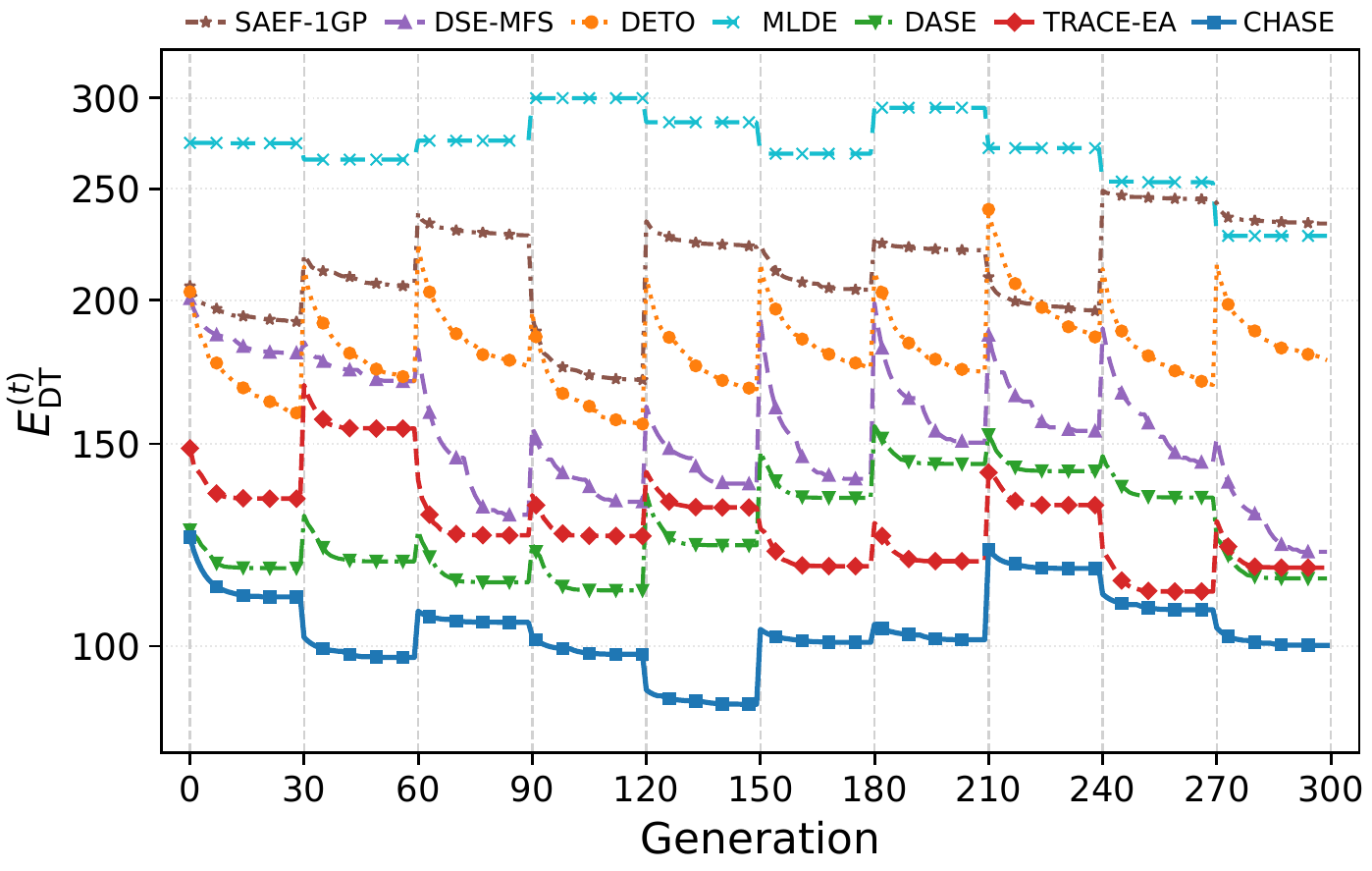}
    }
    \subfloat[GMPB F3 \label{fig:GMPB-F3}]{
        \includegraphics[width=0.3\textwidth]{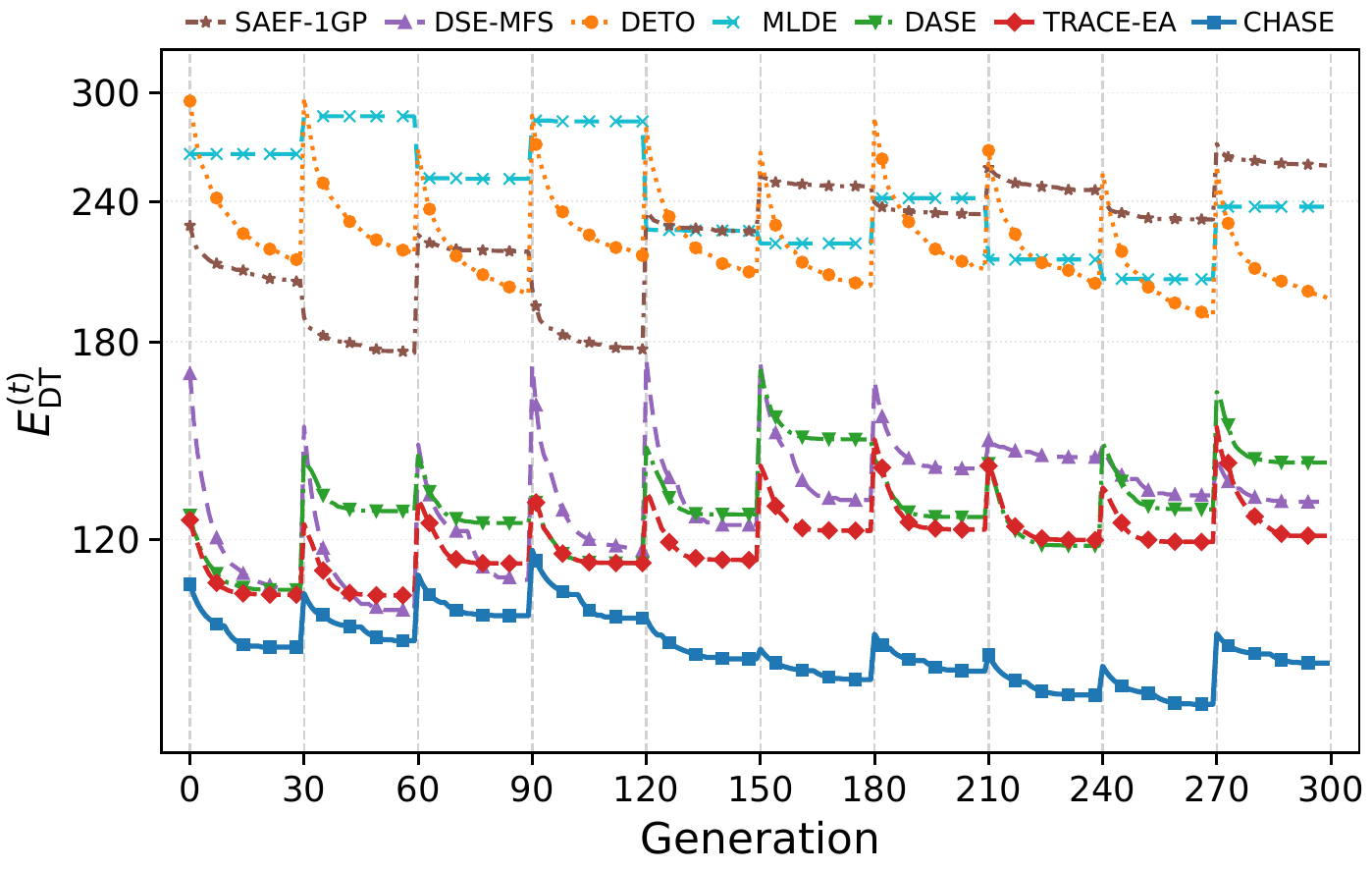}
    }
    \subfloat[GMPB F5 \label{fig:GMPB-F5}]{
        \includegraphics[width=0.3\textwidth]{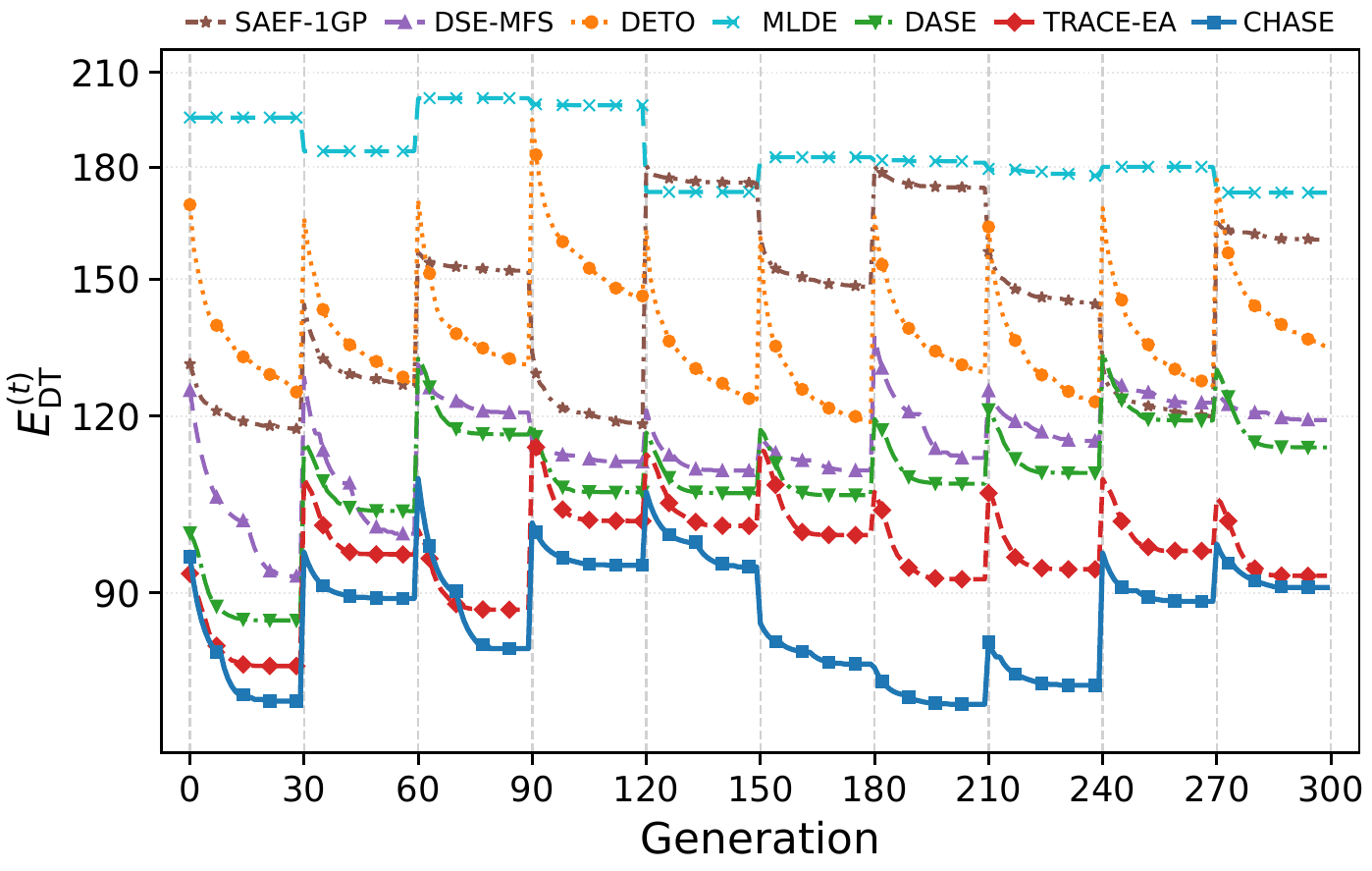}
    }
   
    \caption{The convergence trajectories of $E_{\text{DT}}^{(t)}$ on the first time step in 10 environments.}
    \label{fig:SDDEAs-curve}
\end{figure*}

In this section, we compare CHASE against six state-of-the-art SDDEAs.
The $E_{\text{DT}}$ across all $44$ unseen GMPB and DBG instances are listed in~\autoref{tab:sddea_comparison}, where the CHASE controller trained solely on SDDObench is deployed directly without retraining.
Overall, CHASE achieves the best average rank and significantly outperforms every competing SDDEA, followed in order by TRACE-EA, DASE, DSE-MFS, DETO, SAEF-1GP, and MLDE.
On GMPB, CHASE not only significantly reduces dynamic tracking error but also achieves substantially tighter standard deviations, which are over an order of magnitude smaller than those of TRACE-EA and DASE on F1, F3, and F7, demonstrating highly stable tracking under complex moving-peak scenarios.
On DBG, CHASE outperforms competing SDDEAs on the vast majority of instances across diverse composite landscapes and change dynamics, achieving particularly pronounced gains on rotated multi-peak (F1), densely multimodal (F3), and recurrent (D5--D6) regimes as well as chaotic hybrid composition (F6D4).
At the surrogate level, single-GP baselines stripped of active queries struggle severely on rotated, ill-conditioned multi-peak and dense multimodal composite landscapes. 
Specifically, the meta-learned GP initialization of MLDE relies on online infill refinement and thus oversmooths rugged passive landscapes, whereas the static per-stage GP of SAEF-1GP suffers from sample mixing across shifting basins. 
Although DSE-MFS mitigates surrogate collapse through error-weighted model ensembling, its lack of drift segmentation leaves outdated surrogates with residual weights that blur sharp optimal funnels on composite terrains (F2--F6).
Even among drift-aware baselines, DASE and TRACE-EA determine warm-start weights solely from surrogate prediction error and apply a static search configuration across all problems. 
On rotated multi-peak landscapes (GMPB F1--F7 and DBG F1), two environments can exhibit small surrogate errors even after the dominant peak shifts.
Therefore, relying solely on raw prediction similarity over-weights stale elites, whereas fixed exploitation operators lock the population onto false peaks or deceptive composite plateaus (such as Ackley F5 and hybrid F6), directly explaining their elevated variance on GMPB.
Notably, DETO surpasses CHASE in five DBG cases, where clustering favors smooth quadratic funnels (Sphere F2 and Griewank F4) or central-funnel plateaus (Ackley F5) under abrupt changes (D2--D4), and direct elite carry-over suits small-step perturbations on regular Rastrigin (F3D1). 
Yet without drift segmentation or transferability verification, this same mechanism incurs severe negative transfer on rotated multi-peak landscapes (GMPB F1--F8 and DBG F1) and starves surrogates on incremental or recurrent drifts (DBG F2D1 and F4D1), ranking DETO fifth overall. 
On GMPB F8, although DASE attains a slightly lower mean error, CHASE substantially reduces the standard deviation, demonstrating stronger tracking stability.
In contrast, CHASE filters archived models via multi-faceted transferability cues and forwards the historical context to the search actors, allowing exploratory operators to override exploitation lock-in whenever transferability is uncertain.

\autoref{fig:SDDEAs-curve} plots the dynamic tracking error $E_{\text{DT}}^{(t)}$ convergence trajectories on representative instances, visually corroborating these mechanistic differences. 
Among the compared baselines, MLDE flattens into near-horizontal plateaus within each window due to the lack of active infill guidance, DETO produces the sharpest upward error spikes at shift boundaries from unverified elite transfers, and SAEF-1GP and DSE-MFS recover sluggishly from elevated post-drift error levels. 
Comparing CHASE directly against TRACE-EA and DASE reveals three clear advantages along the trajectories: (i) smaller post-drift error jumps, confirming that selective cross-environment weighting filters out harmful historical models at regime boundaries; (ii) steeper and more sustained within-environment descent, whereas the other two methods often plateau in early generations under static search configurations, verifying the benefit of context-conditioned search control; and (iii) a progressively widening late-stream margin, as CHASE starts close to the drift-aware baselines initially but steadily pulls ahead over subsequent transitions, confirming that optimizing the cumulative log-ratio reward within an environment-level MDP populates the archive with cleaner surrogates and higher-quality elites that compound across environments and problems.

\subsection{Ablation Study}

\begin{table*}[t]\scriptsize
\centering
\setlength{\aboverulesep}{0pt}\setlength{\belowrulesep}{0pt}
\caption{Ablation study results on GMPB and DBG. The best results are highlighted in \textbf{bold}.}
\label{tab:ablation}
{
\resizebox{\textwidth}{!}{
\begin{tabular}{l|l|c|c|c|c|c|>{\columncolor{leadcol}}c}
\toprule
\multicolumn{2}{c|}{Instance} & CHASE-w/o-KU & CHASE-w/o-M & CHASE-w/o-F & CHASE-w/o-Cr & CHASE-fixed & CHASE \\
\midrule
\multirow{8}{*}{GMPB} & F1 & 1.99e+02$\pm$1.67e+01 ($+$) & 1.41e+02$\pm$1.35e+01 ($+$) & 2.01e+02$\pm$1.30e+01 ($+$) & 2.23e+02$\pm$2.00e+01 ($+$) & 1.35e+02$\pm$1.99e+01 ($+$) & \textbf{1.15e+02$\pm$1.24e+00} \\ \cline{2-8}
& F2 & 1.30e+02$\pm$2.48e+01 ($+$) & 3.22e+02$\pm$2.83e+01 ($+$) & 2.16e+02$\pm$2.54e+01 ($+$) & 3.08e+02$\pm$2.53e+01 ($+$) & 1.40e+02$\pm$1.65e+01 ($+$) & \textbf{1.15e+02$\pm$5.03e+00} \\ \cline{2-8}
& F3 & 1.92e+02$\pm$7.26e+01 ($+$) & 1.90e+02$\pm$4.59e+01 ($+$) & 1.73e+02$\pm$4.35e+01 ($+$) & 1.62e+02$\pm$3.65e+01 ($+$) & 2.00e+02$\pm$6.87e+01 ($+$) & \textbf{1.31e+02$\pm$1.60e+00} \\ \cline{2-8}
& F4 & 1.29e+02$\pm$5.84e+00 ($+$) & 1.27e+02$\pm$9.13e+00 ($+$) & 1.14e+02$\pm$8.47e+00 ($+$) & 1.21e+02$\pm$1.24e+01 ($+$) & 1.31e+02$\pm$5.69e+00 ($+$) & \textbf{1.04e+02$\pm$2.65e+00} \\ \cline{2-8}
& F5 & 1.09e+02$\pm$6.06e+00 ($+$) & 1.01e+02$\pm$6.24e+00 ($+$) & 1.02e+02$\pm$8.49e+00 ($+$) & 1.07e+02$\pm$7.52e+00 ($+$) & 1.20e+02$\pm$6.23e+00 ($+$) & \textbf{9.48e+01$\pm$4.46e+00} \\ \cline{2-8}
& F6 & 2.88e+02$\pm$3.83e+01 ($+$) & 2.90e+02$\pm$4.71e+01 ($+$) & 2.89e+02$\pm$3.16e+01 ($+$) & 2.88e+02$\pm$2.27e+01 ($+$) & 2.98e+02$\pm$3.50e+01 ($+$) & \textbf{2.44e+02$\pm$1.20e+01} \\ \cline{2-8}
& F7 & 1.53e+02$\pm$5.35e+01 ($+$) & 1.38e+02$\pm$4.34e+01 ($+$) & 1.42e+02$\pm$4.29e+01 ($+$) & 1.46e+02$\pm$4.71e+01 ($+$) & 1.50e+02$\pm$5.16e+01 ($+$) & \textbf{9.25e+01$\pm$1.03e+00} \\ \cline{2-8}
& F8 & 1.87e+02$\pm$4.81e+01 ($+$) & 2.02e+02$\pm$6.06e+01 ($+$) & 2.09e+02$\pm$7.27e+01 ($+$) & 1.89e+02$\pm$6.69e+01 ($+$) & 1.86e+02$\pm$4.91e+01 ($+$) & \textbf{1.59e+02$\pm$5.75e+00} \\
\midrule
\multirow{36}{*}{DBG} & F1D1 & \textbf{5.89e+01$\pm$2.81e+00} ($\approx$) & 6.06e+01$\pm$1.35e+00 ($+$) & 5.93e+01$\pm$1.95e+00 ($\approx$) & 5.96e+01$\pm$2.06e+00 ($\approx$) & 5.98e+01$\pm$2.49e+00 ($\approx$) & 5.90e+01$\pm$1.69e+00 \\ \cline{2-8}
& F1D2 & 5.70e+01$\pm$3.24e+00 ($\approx$) & 5.66e+01$\pm$2.65e+00 ($\approx$) & 5.63e+01$\pm$1.83e+00 ($\approx$) & 5.78e+01$\pm$2.25e+00 ($+$) & 5.87e+01$\pm$2.91e+00 ($+$) & \textbf{5.57e+01$\pm$1.37e+00} \\ \cline{2-8}
& F1D3 & 5.25e+01$\pm$2.96e+00 ($+$) & 5.26e+01$\pm$3.65e+00 ($+$) & 5.12e+01$\pm$2.65e+00 ($\approx$) & 5.56e+01$\pm$2.97e+00 ($+$) & 5.60e+01$\pm$2.84e+00 ($+$) & \textbf{5.02e+01$\pm$6.57e-01} \\ \cline{2-8}
& F1D4 & 4.99e+01$\pm$1.50e+00 ($\approx$) & 5.00e+01$\pm$9.73e+00 ($\approx$) & 5.00e+01$\pm$8.62e+00 ($\approx$) & 4.99e+01$\pm$9.55e-02 ($\approx$) & 5.13e+01$\pm$1.52e-01 ($+$) & \textbf{4.91e+01$\pm$1.87e+00} \\ \cline{2-8}
& F1D5 & 4.29e+01$\pm$4.02e+00 ($+$) & 4.34e+01$\pm$1.81e+00 ($+$) & 4.34e+01$\pm$2.61e+00 ($+$) & 4.33e+01$\pm$3.28e+00 ($+$) & 4.69e+01$\pm$2.80e-01 ($+$) & \textbf{3.96e+01$\pm$9.00e-01} \\ \cline{2-8}
& F1D6 & 4.54e+01$\pm$8.41e+00 ($\approx$) & 4.42e+01$\pm$7.13e+00 ($\approx$) & 4.45e+01$\pm$6.29e+00 ($\approx$) & 4.39e+01$\pm$7.25e+00 ($\approx$) & 4.80e+01$\pm$6.75e-01 ($+$) & \textbf{4.24e+01$\pm$1.54e+00} \\ \cline{2-8}
& F2D1 & 4.52e+02$\pm$3.89e+01 ($+$) & 4.54e+02$\pm$5.13e+00 ($+$) & 4.57e+02$\pm$2.23e+00 ($+$) & 4.51e+02$\pm$3.48e+00 ($+$) & 4.69e+02$\pm$7.38e+00 ($+$) & \textbf{4.44e+02$\pm$1.59e+01} \\ \cline{2-8}
& F2D2 & 4.60e+02$\pm$1.70e+01 ($\approx$) & 4.57e+02$\pm$2.36e+00 ($+$) & 4.57e+02$\pm$2.48e+00 ($+$) & 4.55e+02$\pm$2.33e+00 ($\approx$) & 4.70e+02$\pm$2.83e+00 ($+$) & \textbf{4.46e+02$\pm$1.75e+01} \\ \cline{2-8}
& F2D3 & 4.42e+02$\pm$1.92e+01 ($+$) & 4.56e+02$\pm$2.66e+01 ($+$) & 4.56e+02$\pm$1.67e+00 ($+$) & 4.54e+02$\pm$2.65e+00 ($+$) & 4.70e+02$\pm$1.64e+00 ($+$) & \textbf{4.40e+02$\pm$1.42e+01} \\ \cline{2-8}
& F2D4 & 3.31e+02$\pm$1.69e+01 ($+$) & 3.42e+02$\pm$6.52e+00 ($+$) & 3.41e+02$\pm$6.57e-01 ($+$) & 3.35e+02$\pm$8.16e-01 ($+$) & 3.90e+02$\pm$1.48e+00 ($+$) & \textbf{3.20e+02$\pm$9.24e+00} \\ \cline{2-8}
& F2D5 & 4.50e+02$\pm$1.70e-01 ($+$) & 4.47e+02$\pm$1.26e+00 ($+$) & 4.46e+02$\pm$1.97e+00 ($+$) & 4.45e+02$\pm$2.09e+00 ($+$) & 4.57e+02$\pm$1.16e+00 ($+$) & \textbf{4.39e+02$\pm$6.61e+00} \\ \cline{2-8}
& F2D6 & 4.50e+02$\pm$3.05e+01 ($\approx$) & 4.49e+02$\pm$1.68e+01 ($\approx$) & 4.49e+02$\pm$1.67e+01 ($\approx$) & 4.46e+02$\pm$1.21e+01 ($\approx$) & 4.58e+02$\pm$2.66e+01 ($+$) & \textbf{4.40e+02$\pm$1.17e+01} \\ \cline{2-8}
& F3D1 & 1.02e+03$\pm$7.40e+01 ($\approx$) & 1.01e+03$\pm$6.07e+01 ($\approx$) & 1.01e+03$\pm$3.84e+01 ($\approx$) & 1.01e+03$\pm$4.35e+01 ($\approx$) & 1.01e+03$\pm$6.43e+01 ($\approx$) & \textbf{1.00e+03$\pm$2.33e+01} \\ \cline{2-8}
& F3D2 & 1.01e+03$\pm$6.18e+01 ($+$) & 1.00e+03$\pm$5.67e+01 ($+$) & 1.00e+03$\pm$4.55e+01 ($+$) & 1.00e+03$\pm$8.02e+01 ($\approx$) & 1.02e+03$\pm$5.80e+00 ($+$) & \textbf{9.87e+02$\pm$1.64e+01} \\ \cline{2-8}
& F3D3 & 1.01e+03$\pm$4.98e+01 ($\approx$) & 1.00e+03$\pm$6.48e+01 ($\approx$) & 1.00e+03$\pm$7.64e+01 ($\approx$) & 1.00e+03$\pm$5.16e+01 ($\approx$) & 1.02e+03$\pm$6.42e+01 ($+$) & \textbf{9.95e+02$\pm$1.48e+01} \\ \cline{2-8}
& F3D4 & 9.44e+02$\pm$3.16e+01 ($+$) & 9.33e+02$\pm$4.14e+01 ($+$) & 9.36e+02$\pm$3.83e+01 ($+$) & 9.30e+02$\pm$3.06e+01 ($+$) & 9.45e+02$\pm$5.47e+01 ($+$) & \textbf{8.99e+02$\pm$1.85e+01} \\ \cline{2-8}
& F3D5 & 1.00e+03$\pm$8.26e+01 ($\approx$) & 9.99e+02$\pm$6.51e+01 ($\approx$) & 9.98e+02$\pm$5.59e+01 ($\approx$) & 9.96e+02$\pm$4.22e+01 ($\approx$) & 1.01e+03$\pm$8.57e+01 ($\approx$) & \textbf{9.90e+02$\pm$4.25e+01} \\ \cline{2-8}
& F3D6 & 1.00e+03$\pm$4.81e+01 ($\approx$) & 1.00e+03$\pm$6.60e+01 ($\approx$) & 9.96e+02$\pm$7.96e+01 ($\approx$) & 9.98e+02$\pm$7.21e+01 ($\approx$) & 1.01e+03$\pm$6.01e+01 ($+$) & \textbf{9.80e+02$\pm$3.24e+01} \\ \cline{2-8}
& F4D1 & 5.20e+02$\pm$2.26e+01 ($+$) & 5.13e+02$\pm$4.04e+01 ($\approx$) & 5.16e+02$\pm$3.79e+01 ($+$) & 5.15e+02$\pm$4.28e+01 ($\approx$) & 5.27e+02$\pm$5.04e+00 ($+$) & \textbf{5.00e+02$\pm$1.83e+01} \\ \cline{2-8}
& F4D2 & 5.19e+02$\pm$1.13e+00 ($+$) & 5.17e+02$\pm$7.37e-01 ($+$) & 5.18e+02$\pm$2.22e+00 ($+$) & 5.14e+02$\pm$1.89e+00 ($+$) & 5.25e+02$\pm$2.20e+00 ($+$) & \textbf{5.06e+02$\pm$6.94e+00} \\ \cline{2-8}
& F4D3 & 5.23e+02$\pm$1.90e+01 ($+$) & 5.16e+02$\pm$2.47e+01 ($+$) & 5.16e+02$\pm$1.72e+01 ($+$) & 5.13e+02$\pm$2.23e+01 ($\approx$) & 5.31e+02$\pm$2.62e+00 ($+$) & \textbf{5.04e+02$\pm$1.21e+01} \\ \cline{2-8}
& F4D4 & 4.30e+02$\pm$2.36e+01 ($+$) & 4.16e+02$\pm$9.23e+01 ($\approx$) & 4.00e+02$\pm$5.80e+01 ($\approx$) & 4.21e+02$\pm$3.90e+01 ($+$) & 4.51e+02$\pm$2.20e+00 ($+$) & \textbf{3.85e+02$\pm$1.64e+01} \\ \cline{2-8}
& F4D5 & 5.09e+02$\pm$2.92e+01 ($\approx$) & 5.06e+02$\pm$1.45e+01 ($\approx$) & 5.07e+02$\pm$2.11e+01 ($\approx$) & 5.06e+02$\pm$1.60e+01 ($\approx$) & 5.18e+02$\pm$2.51e+00 ($+$) & \textbf{5.00e+02$\pm$1.71e+01} \\ \cline{2-8}
& F4D6 & 5.15e+02$\pm$4.15e+00 ($+$) & 5.09e+02$\pm$1.52e+00 ($+$) & 5.08e+02$\pm$2.00e+00 ($+$) & 5.07e+02$\pm$1.64e+00 ($+$) & 5.18e+02$\pm$1.58e+00 ($+$) & \textbf{5.00e+02$\pm$6.47e+00} \\ \cline{2-8}
& F5D1 & 1.35e+03$\pm$2.26e+01 ($+$) & 1.33e+03$\pm$1.83e+01 ($+$) & 1.32e+03$\pm$9.71e+00 ($\approx$) & 1.34e+03$\pm$2.55e+01 ($+$) & 1.37e+03$\pm$2.46e+01 ($+$) & \textbf{1.31e+03$\pm$3.93e+01} \\ \cline{2-8}
& F5D2 & 1.37e+03$\pm$8.65e+01 ($+$) & 1.35e+03$\pm$4.81e+01 ($+$) & 1.36e+03$\pm$5.76e+01 ($+$) & 1.35e+03$\pm$4.71e+01 ($+$) & 1.38e+03$\pm$1.15e+01 ($+$) & \textbf{1.32e+03$\pm$3.76e+01} \\ \cline{2-8}
& F5D3 & 1.37e+03$\pm$6.15e+00 ($+$) & 1.35e+03$\pm$1.03e+01 ($+$) & 1.36e+03$\pm$9.05e+00 ($+$) & 1.36e+03$\pm$4.78e+00 ($+$) & 1.39e+03$\pm$9.94e+00 ($+$) & \textbf{1.31e+03$\pm$3.74e+01} \\ \cline{2-8}
& F5D4 & 1.10e+03$\pm$6.86e+01 ($+$) & 1.03e+03$\pm$6.44e+01 ($+$) & 1.03e+03$\pm$9.69e+01 ($\approx$) & 1.02e+03$\pm$7.85e+01 ($\approx$) & 1.21e+03$\pm$1.08e+01 ($+$) & \textbf{9.96e+02$\pm$3.65e+01} \\ \cline{2-8}
& F5D5 & 1.30e+03$\pm$7.69e+00 ($+$) & 1.29e+03$\pm$8.29e+00 ($+$) & 1.29e+03$\pm$9.17e+00 ($+$) & 1.29e+03$\pm$1.48e+01 ($+$) & 1.33e+03$\pm$1.13e+01 ($+$) & \textbf{1.27e+03$\pm$4.10e+01} \\ \cline{2-8}
& F5D6 & 1.33e+03$\pm$8.44e+00 ($+$) & 1.31e+03$\pm$1.42e+01 ($+$) & 1.31e+03$\pm$8.99e+00 ($+$) & 1.30e+03$\pm$1.55e+01 ($\approx$) & 1.35e+03$\pm$1.25e+01 ($+$) & \textbf{1.29e+03$\pm$5.08e+01} \\ \cline{2-8}
& F6D1 & 1.13e+03$\pm$6.70e+01 ($\approx$) & 1.12e+03$\pm$5.47e+01 ($\approx$) & 1.12e+03$\pm$7.16e+01 ($\approx$) & 1.12e+03$\pm$4.46e+01 ($\approx$) & 1.14e+03$\pm$7.61e+00 ($+$) & \textbf{1.12e+03$\pm$1.82e+01} \\ \cline{2-8}
& F6D2 & 1.13e+03$\pm$6.03e+00 ($\approx$) & 1.13e+03$\pm$4.09e+00 ($\approx$) & 1.13e+03$\pm$6.26e+00 ($\approx$) & 1.12e+03$\pm$5.18e+00 ($\approx$) & 1.14e+03$\pm$5.47e+00 ($+$) & \textbf{1.12e+03$\pm$5.11e+01} \\ \cline{2-8}
& F6D3 & 1.13e+03$\pm$8.19e+00 ($\approx$) & 1.13e+03$\pm$5.63e+00 ($\approx$) & 1.13e+03$\pm$6.00e+00 ($\approx$) & 1.12e+03$\pm$5.99e+00 ($\approx$) & 1.14e+03$\pm$8.30e+00 ($+$) & \textbf{1.12e+03$\pm$4.91e+01} \\ \cline{2-8}
& F6D4 & 1.00e+03$\pm$2.64e+01 ($+$) & 9.98e+02$\pm$4.96e+01 ($+$) & 9.93e+02$\pm$2.87e+01 ($+$) & 9.89e+02$\pm$3.09e+01 ($+$) & 1.01e+03$\pm$7.20e+01 ($+$) & \textbf{8.93e+02$\pm$1.46e+01} \\ \cline{2-8}
& F6D5 & 1.12e+03$\pm$6.84e+01 ($\approx$) & 1.12e+03$\pm$9.03e+01 ($\approx$) & 1.12e+03$\pm$6.66e+01 ($\approx$) & \textbf{1.11e+03$\pm$8.32e+01} ($\approx$) & 1.13e+03$\pm$7.00e+01 ($\approx$) & 1.13e+03$\pm$1.80e+01 \\ \cline{2-8}
& F6D6 & 1.12e+03$\pm$6.09e+01 ($\approx$) & 1.13e+03$\pm$8.94e+01 ($\approx$) & 1.13e+03$\pm$7.80e+01 ($\approx$) & \textbf{1.11e+03$\pm$8.34e+01} ($\approx$) & 1.12e+03$\pm$6.29e+01 ($\approx$) & 1.12e+03$\pm$4.47e+01 \\ \midrule
\rowcolor{bandbg}
\multicolumn{2}{c|}{$+/{\approx}/-$} & 28/16/0 & 28/16/0 & 25/19/0 & 24/20/0 & 39/5/0 & N/A \\ \cline{3-8}
\rowcolor{bandbg}
\multicolumn{2}{c|}{Average Rank} & 5 (4.24) & 4 (3.64) & 3 (3.50) & 2 (2.83) & 6 (5.57) & \textbf{1 (1.23)} \\
\bottomrule
\end{tabular}
}
}
\end{table*}

In this section, to examine the individual contributions of each component in CHASE to post-drift adaptation, we construct five ablated variants and compare them against the full framework on GMPB and DBG. The five variants are defined as follows:
\begin{itemize}
    \item \textbf{CHASE-w/o-KU:} This variant excludes the historical knowledge actor $\pi_\theta^{\text{KU}}$ from the controller. 
    Instead of learning cross-environment relevance weights $\vect{a}_k^{\text{KU}}$, it directly reuses all historical environments in the archive $\mathcal{A}$ with equal weights.
    \item \textbf{CHASE-w/o-M:} This variant removes the mutation operator actor $\pi_\theta^{\text{M}}$ from the controller. Rather than dynamically selecting among the five candidate mutation operators, the DE search optimizer is restricted to the fixed default mutation operator DE/rand/1 ($a_k^{\text{M}} = 1$ in \autoref{tab:action_space}).
    \item \textbf{CHASE-w/o-F:} This variant removes the mutation scale actor $\pi_\theta^{\text{F}}$ from the controller. The mutation scale is fixed to the default constant $a_k^{\text{F}} = 0.5$ in all environments.
    \item \textbf{CHASE-w/o-Cr:} This variant removes the crossover probability actor $\pi_\theta^{\text{Cr}}$ from the controller. The crossover probability is fixed to the default constant $a_k^{\text{Cr}} = 0.9$ in all environments.
    \item \textbf{CHASE-fixed:} This variant removes the entire coordinated controller $\pi_\theta$ from CHASE. It reuses all archived historical environments with equal weights as in CHASE-w/o-KU while adopting the fixed DE configuration of $a_k^{\text{M}} = 1$, $a_k^{\text{F}} = 0.5$, and $a_k^{\text{Cr}} = 0.9$.
\end{itemize}
The ablation results across the GMPB and DBG benchmarks are summarized in \autoref{tab:ablation}, and our discussion of the results is presented below.
Overall, the full CHASE framework attains the best average rank with zero statistically significant losses against any variant, followed in order by CHASE-w/o-Cr, CHASE-w/o-F, CHASE-w/o-M, CHASE-w/o-KU, and CHASE-fixed.
Among the single-actor ablations, removing the historical knowledge actor in CHASE-w/o-KU causes the largest overall degradation, confirming the primary role of learned cross-environment knowledge utilization.
Uniform weighting of all archived environments injects obsolete models and stale elites into the current search, corrupting surrogate fidelity and misguiding population initialization under abrupt and rotational shifts even when search adaptation remains active.
Among the evolutionary search actors, fixing the mutation operator in CHASE-w/o-M incurs the heaviest penalty because tuning scaling and crossover parameters alone lack the adaptive exploration–exploitation balance of the DE/rand/1 operator on misleading post-drift peaks.
Likewise, fixing the mutation scaling factor in CHASE-w/o-F or the crossover probability in CHASE-w/o-Cr restricts step-size regulation and variable linkage adaptation across landscapes with contrasting conditioning and separability, particularly on GMPB.
Disabling the entire controller in CHASE-fixed degrades performance far more severely than ablating either knowledge utilization or search configuration alone, while removing any single actor markedly inflates variance across complex moving-peak transitions.
Together, these results confirm that the effectiveness of CHASE stems from the tight coupling between selective historical knowledge utilization and context-conditioned evolutionary search.

\section{Application to Real-world \\ Dynamic Wind Farm Wake Steering}
\label{sec:wind_farm}

With the rapid expansion of renewable energy, modern wind farms deploy multiple wind turbines densely in a confined area, intensifying aerodynamic interactions among neighboring units.
When an upstream turbine extracts kinetic energy from the incoming airflow, its rotating blades decelerate the wind and disrupt the smooth flow into irregular velocity fluctuations known as turbulence. 
Consequently, a downstream wake forms with a substantial wind-speed deficit and elevated turbulence intensity~\cite{bastankhah2016experimental}. 
Downstream turbines operating inside such wakes suffer severe power losses~\cite{meyers2022Wind,bay2023cumulative}. 
Active wake steering is an effective flow control strategy that intentionally yaws upstream turbines relative to the incoming wind direction, exploiting the resulting lateral reaction force to deflect wakes away from downstream rotors. 
Although yawing an upstream turbine lowers its individual output, proper yaw coordination can boost downstream generation enough to achieve a net farm power gain, whereas improper yaw angles lead to net power losses~\cite{howland2019wind}.
In practice, wind conditions evolve continuously over time, causing the optimal yaw configuration to drift dynamically. 
Meanwhile, evaluating candidate yaw solutions relies on computationally expensive aerodynamic flow simulations, leaving only limited passively observed data at each time step. 

In this section, we apply the proposed CHASE to dynamic wind farm wake steering. 
We first describe the problem formulation and then present the simulation settings and experimental comparisons.

\begin{figure}[t]
\centering
\includegraphics[width=\columnwidth]{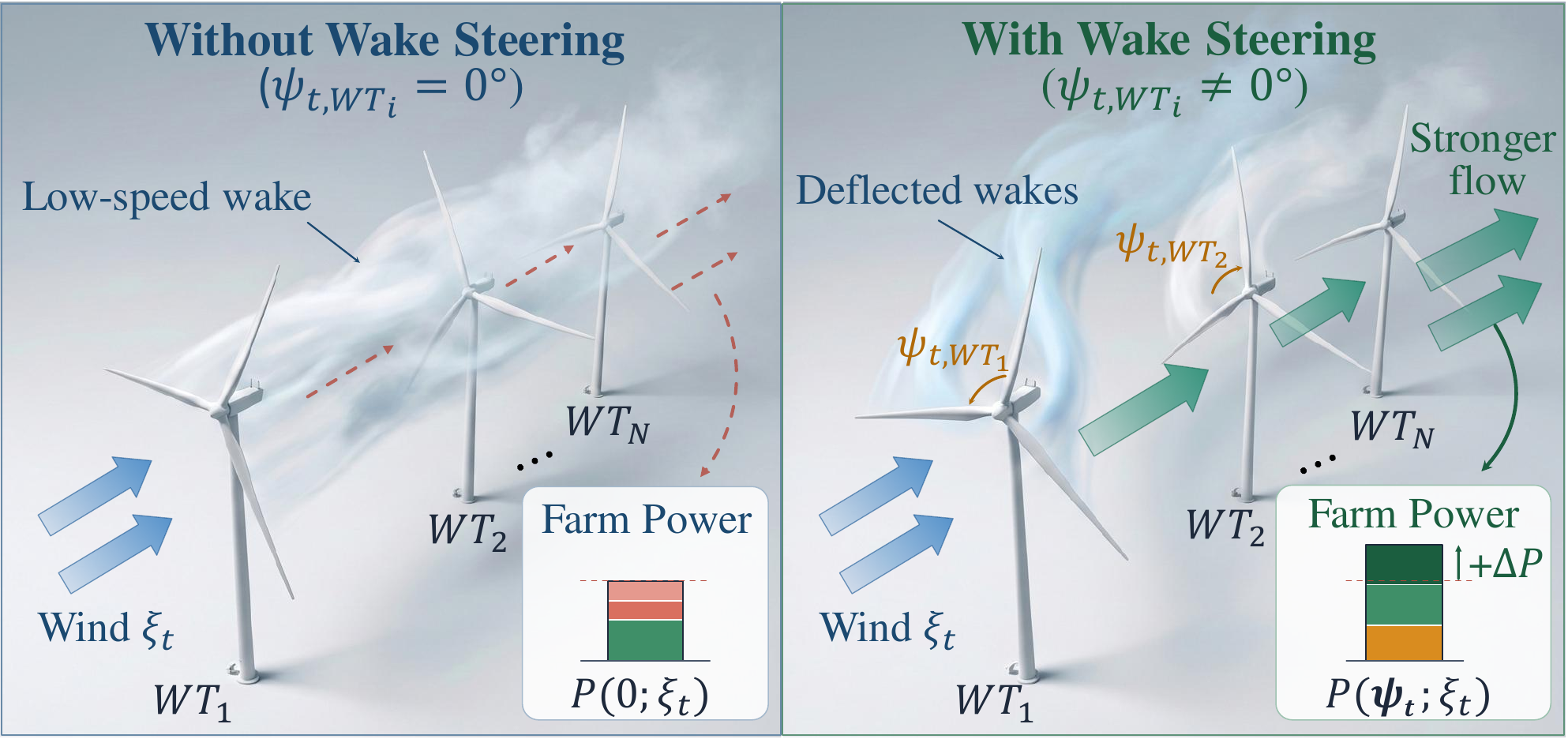}
\caption{Illustration of dynamic wind farm wake steering.}
\label{fig:wake_schematic}
\end{figure}

\subsection{Problem Formulation}
In a wind farm with $d$ turbines, each turbine $i$ at time step $t$ is controlled by its yaw offset angle $\psi_{t,i}$ relative to the incoming wind direction, which is measured in degrees.
Dynamic wind farm wake steering concurrently coordinates the yaw offset angles of all turbines to maximize aggregate power production over evolving wind conditions, as illustrated in~\autoref{fig:wake_schematic}.

The dynamic wind farm wake steering problem over $T$ time steps is formulated as follows:
\begin{equation}
\label{eq:wind_farm}
\begin{aligned}
    \max_{\{\vect{\psi}_t\}_{t=1}^{T}} \, & \sum_{t=1}^{T} P(\vect{\psi}_t; \vect{\xi}_t) = \sum_{t=1}^{T} \sum_{i=1}^{d} P_i(\vect{\psi}_t; \vect{\xi}_t) \\
    \text{s.t.} \, & \vect{\psi}_t = [\psi_{t,1}, \psi_{t,2}, \dots, \psi_{t,d}]^{\top} \\
    & \psi_{\min} \le \psi_{t,i} \le \psi_{\max}, \quad i = 1, 2, \dots, d \\
    & \vect{\xi}_t = (U_t, \varphi_t, I_t) \\
    & U_t \in [U_{\min}, U_{\max}] \\
    & \varphi_t \in [0^{\circ}, 360^{\circ}) \\
    & I_t \in [I_{\min}, I_{\max}] \\
    & P_i(\vect{\psi}_t; \vect{\xi}_t) = \mathcal{S}_i(\vect{\psi}_t; \vect{\xi}_t),
\end{aligned}
\end{equation}
where $d$ is the number of turbines, $\vect{\psi}_t$ denotes the yaw offset angle vector at time step $t$, and $\psi_{\min}$ and $\psi_{\max}$ represent the lower and upper bounds of the allowable yaw angle, respectively.
The external atmospheric inflow condition is characterized by $\vect{\xi}_t = (U_t, \varphi_t, I_t)$, where $U_t$, $\varphi_t$, and $I_t$ denote the time-varying incoming wind speed, wind direction, and turbulence intensity within their physical operating ranges $[U_{\min}, U_{\max}]$, $[0^{\circ}, 360^{\circ})$, and $[I_{\min}, I_{\max}]$, respectively. 
Structural and site parameters of the wind farm, such as turbine coordinates, rotor diameters, and hub heights, are fixed once deployed and are thus not treated as decision variables.
Finally, $P_i(\vect{\psi}_t; \vect{\xi}_t)$ denotes the power output of the turbine $i$ computed by the aerodynamic flow simulator, and the overall objective is to maximize the total farm power across all time steps~\cite{bay2023cumulative}.

\begin{figure}[t]
    \centering
    \subfloat[IEA37-16 \label{fig:iea37-16}]{
        \includegraphics[width=0.3\linewidth]{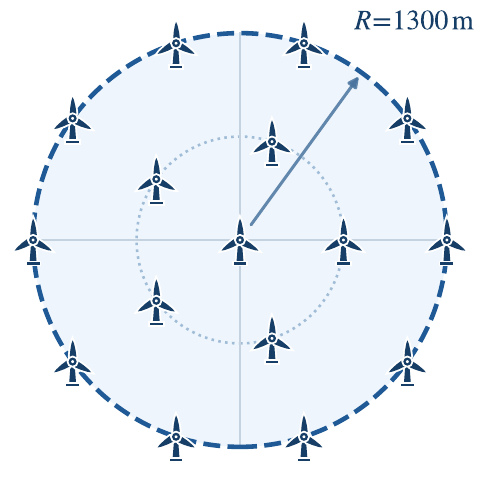}
    }
    \subfloat[IEA37-36 \label{fig:iea37-36}]{
        \includegraphics[width=0.3\linewidth]{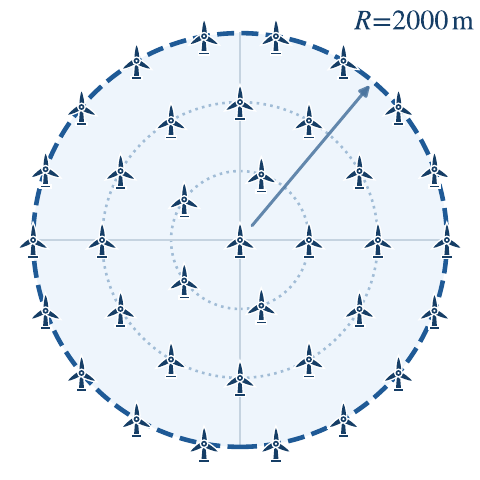}
    }
    \subfloat[IEA37-64 \label{fig:iea37-64}]{
        \includegraphics[width=0.3\linewidth]{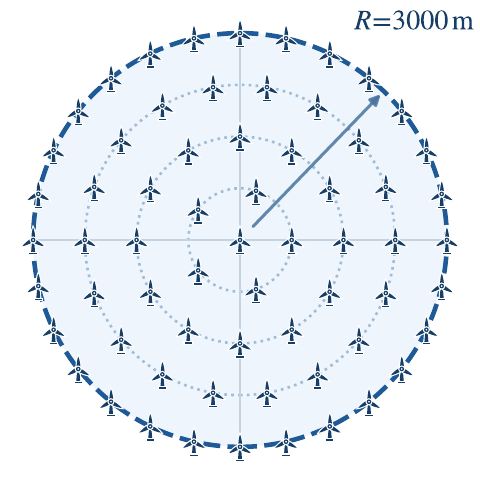}
    }
    \caption{The three IEA37 wind farms ($16$, $36$, and $64$ wind turbines) were used for dynamic wake steering.}
    \label{fig:iea37-layout}
\end{figure}

\subsection{Simulations and Results}
We adopt three wind farm layouts from the IEA37 benchmark~\cite{baker2019best} as shown in~\autoref{fig:iea37-layout}, comprising 16, 36, and 64 turbines, to construct three dynamic wake steering tasks: IEA37-16, IEA37-36, and IEA37-64, corresponding to $d = 16$, $36$, and $64$ yaw decision variables, respectively.
For the yaw configuration $\boldsymbol{\psi}_t$ and inflow condition $\boldsymbol{\xi}_t$, the turbine outputs $P_i(\boldsymbol{\psi}_t; \boldsymbol{\xi}_t)$ and total farm power $P(\boldsymbol{\psi}_t; \boldsymbol{\xi}_t)$ in~\autoref{eq:wind_farm} are computed using the FLORIS wind farm controls simulator~\cite{floris2024}, configured with the cumulative-curl wake velocity-deficit model~\cite{bay2023cumulative} and the wake deflection model~\cite{bastankhah2016experimental}.
To simulate time-varying atmospheric inflows, we construct a continuous wind-condition stream of $T = 1800$ consecutive time steps over evolving $\boldsymbol{\xi}_t$, where 30 passively collected observations arrive at each time step.
Throughout the stream, FLORIS is strictly used to compute power for these observations and evaluate the final yaw solutions at each time step, with no external active queries permitted during optimization.
Crucially, the CHASE controller $\pi_{\theta}$ trained offline solely on SDDObench is deployed directly in a zero-shot manner across all three wind farm scales without any fine-tuning.

In addition to the six competing SDDEAs, namely SAEF-1GP~\cite{luo2018surrogate}, DSE-MFS~\cite{yang2023data}, DETO~\cite{li2023data}, MLDE~\cite{zhang2024solving}, DASE~\cite{zhong2025data}, and TRACE-EA~\cite{zhong2026trace}, we include two reference baselines: 1) Data-best: directly selecting the best yaw configuration observed in the current dataset; 2) random search (RS): random search within the feasible yaw bounds. 
Each algorithm performs 20 independent runs. 
To quantify farm-level energy output relative to greedy alignment without wake steering, where $\vect{\psi}_t = \vect{0}$, we adopt the Relative Annual Energy Production (rAEP) as follows:
\begin{equation}
\label{eq:raep}
    \text{rAEP} = \frac{\sum_{t=1}^{T} P(\vect{\psi}_t^*; \vect{\xi}_t)}{\sum_{t=1}^{T} P(\vect{0}; \vect{\xi}_t)} \times 100\%,
\end{equation}
where $\vect{\psi}_t^*$ is the yaw configuration output by an algorithm at the time step $t$. 
Values above $100\%$ indicate net energy gains over the no-steering baseline, whereas values below $100\%$ indicate that improper yaw offsets reduce total farm output.

\begin{figure}
    \centering
    \includegraphics[width=\linewidth]{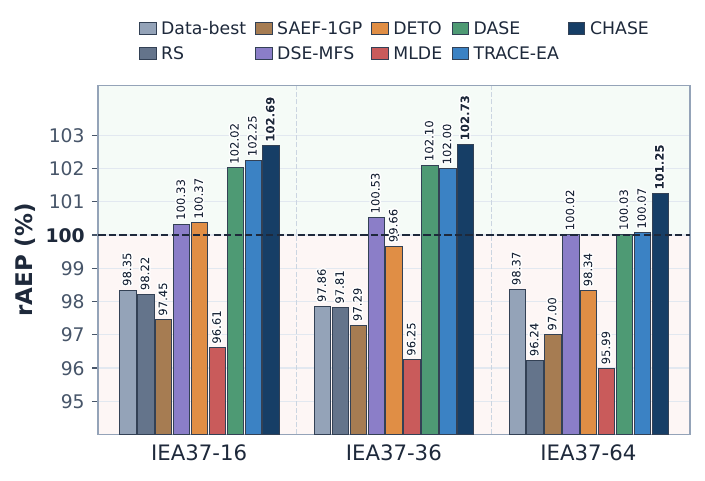}
    \caption{The comparison results on dynamic wake steering.}
    \label{fig:wind_results}
\end{figure}

As shown in \autoref{fig:wind_results}, CHASE consistently achieves the highest rAEP across all three wind farm scales, confirming reliable zero-shot generalization to real-world dynamic wind farm wake steering up to 64 dimensions.
In contrast, Data-best, RS, MLDE, and SAEF-1GP remain below the $100\%$ no-steering baseline on all three tasks, while DETO and DSE-MFS attain only marginal gains on IEA37-16 and deteriorate as farm scale grows, with DETO falling below the baseline from IEA37-36 onward and DSE-MFS shrinking to negligible gains on IEA37-64.
This degradation reflects the vulnerability of non-drift-aware methods to mixed wind regimes and surrogate bias under passive observation streams.
Although the drift-aware baselines DASE and TRACE-EA substantially outperform other competitors on IEA37-16 and IEA37-36, CHASE surpasses both across every scale.
Crucially, this margin widens sharply on IEA37-64, where both drift-aware baselines drop close to the $100\%$ baseline while CHASE sustains a clear net energy gain.
Because CHASE shares the same drift detector and archiving backbone with TRACE-EA, its sustained superiority at larger scales directly demonstrates that coordinating learned historical knowledge utilization with adaptive evolutionary search mitigates severe high-dimensional data sparsity and coupled wake interactions far more effectively than handcrafted heuristics and static search configurations.

\section{Conclusion}
\label{sec:conclusion}
In this paper, we propose CHASE, a closed-loop holistic agentic system for evolution in SDDO.
Rather than relying on handcrafted knowledge-reuse heuristics and static search settings, CHASE formulates post-drift adaptation as an environment-level MDP that unifies historical knowledge utilization and evolutionary search configuration.
Specifically, CHASE employs a coordinated multi-actor controller in which a historical knowledge actor evaluates pairwise cross-environment relevance to assign adaptive reuse weights for surrogate enhancement and elite solution transfer while aggregating a compact historical context.
Based on this context together with the current environment representation, specialized evolutionary search actors select the mutation operator and adjust the scaling factor and crossover probability to align subsequent search with the updated surrogate and warm-started population.
By combining scale- and dimension-invariant state descriptors, permutation-equivariant archive encoding, and offline training with scale-invariant feedback, the frozen controller can generalize directly to unseen optimization tasks without fine-tuning.
Comprehensive experiments demonstrated the effectiveness and cross-task generalization capability of CHASE. 
Trained solely on SDDObench streams and deployed zero-shot across unseen GMPB and DBG benchmarks, CHASE significantly outperformed all compared baselines in optimization performance. 
The ablation studies further confirmed that each actor contributes meaningfully, with the historical knowledge actor exerting the largest individual impact, while verifying that the superior accuracy and variance reduction of CHASE stem from tightly coupling selective knowledge reuse with context-conditioned evolutionary search.
Furthermore, on dynamic wind farm wake steering tasks scaling from 16 to 64 turbines, the frozen controller consistently attained the highest rAEP, sustaining clear net energy gains.

In future work, it would be appealing to extend CHASE from frozen zero-shot deployment toward online continual learning, enabling the controller to incrementally update its policy during optimization and further enhance its adaptability to unforeseen drifts and complex real-world environments.

\bibliographystyle{IEEEtran}
\bibliography{ref}

\end{document}